\documentclass[11pt,letterpaper]{article}
\usepackage[margin=1in]{geometry}
\usepackage{amsmath,amssymb,amsthm}
\usepackage{graphicx,booktabs,threeparttable,multirow}
\usepackage[numbers,sort&compress]{natbib}
\usepackage[hidelinks]{hyperref}
\theoremstyle{plain}

\newtheorem{theorem}{Theorem}[section]

\newtheorem{prop}[theorem]{Proposition}
\newtheorem{corollary}[theorem]{Corollary}
\theoremstyle{definition}

\newtheorem{assumption}{Assumption}
\newtheorem{remark}{Remark}

\DeclareMathOperator*{\argmin}{arg\,min}

\newcommand{\SuppPathRegularitySufficientSection}{S1}
\newcommand{\SuppOmegaTwoNormApproximationSubsection}{S3.2}
\newcommand{\SuppSufficientMultiplierStabilitySubsection}{S3.3}
\newcommand{\SuppLocalWeightedMEstimationSubsection}{S4.3}
\newcommand{\SuppProductMultiplierProcessControlSubsection}{S4.1}
\newcommand{\SuppCausalProductRatioRateCorollary}{S4.12}
\newcommand{\SuppRatioProductMarginalRateCorollary}{S2.23}
\newcommand{\SuppOriginalInferenceRateVerificationSubsubsection}{S4.1.1}
\newcommand{\SuppOriginalCenteredScoreControlProposition}{S4.6}
\newcommand{\SuppBoundedOriginalProductScoreProposition}{S4.4}
\newcommand{\SuppConditionalExponentialProcessControlProposition}{S4.10}
\newcommand{\SuppLocalWeightedMEstimationLemma}{S4.19}
\newcommand{\SuppProofsDensityRatioSection}{S2}
\newcommand{\SuppProofsCausalInferenceSection}{S4}
\newcommand{\SuppAdaptiveRatioGreedyBoundCorollary}{S2.9}
\newcommand{\SuppRatioClippedOffsetLemma}{S2.12}
\newcommand{\SuppRatioClippingLossIdentityLemma}{S2.2}
\newcommand{\SuppOracleEnvelopeGeneralizationCorollary}{S2.15}
\newcommand{\SuppBoundedScoreSelectionLemma}{S3.6}
\newcommand{\SuppBoundedScoreBridgeLemma}{S3.7}
\newcommand{\SuppCausalUniformArgminProposition}{S4.14}
\newcommand{\SuppCausalTruncationRemainderLemma}{S4.13}
\newcommand{\SuppProductMultiplierStabilityProposition}{S4.11}
\newcommand{\SuppExperimentSection}{S5}
\title{Augmented Projection Pursuit for Debiased High-Dimensional Causal Inference}
\author{Meilin Wang$^{1}$ \quad Wei Huang$^{2}$ \quad Zheng Zhang$^{1}$\thanks{Corresponding author.}\\[6pt]
  \small $^{1}$Institute of Statistics and Big Data, Renmin University of China\\
  \small $^{2}$School of Mathematics and Statistics, University of Melbourne\\[4pt]
  \footnotesize\texttt{meilinwang@ruc.edu.cn} \quad
  \texttt{wei.huang@unimelb.edu.au} \quad
  \texttt{zhengzhang@ruc.edu.cn}}
\date{}

\begin{document}
\maketitle

\begingroup
\long\def\l{\lvert}%
\long\def\t{\theta}%
\long\def\a{\boldsymbol{a}}%
\long\def\b{\beta}%
\long\def\bb{\boldsymbol{\b}}%
\long\def\bg{\boldsymbol{\gamma}}%
\long\def\S{\Sigma}%
\long\def\L{\Lambda}%
\long\def\s{\sigma}%
\long\def\i{\infty}%
\long\def\F{\mathcal{F}}%
\long\def\R{\mathbb{R}}%
\long\def\P{\mathbb{P}}%
\long\def\Z{\mathbb{Z}}%
\long\def\B{\mathbb{B}}%
\long\def\E{\mathbb{E}}%
\long\def\p{\prime}%
\long\def\x{\boldsymbol{x}}%
\long\def\z{\boldsymbol{z}}%
\long\def\d{\,\mathrm{d}}%
\long\def\Z{\boldsymbol{Z}}%
\long\def\bt{\boldsymbol{\t}}%
\long\def\hatbtb{\hat{\bt}^{(b)}}%
\long\def\ebi{{e}^{(b)}_i}%
\long\def\hatrbi{\hat{r}^{(b)}_i}%
\long\def\M{\mathcal{M}}%
\long\def\0{\boldsymbol{0}}%
\long\def\I{\boldsymbol{I}}%
\long\def\X{\boldsymbol{X}}%
\long\def\c{\boldsymbol{c}}%
\long\def\e{\boldsymbol{e}}%
\long\def\H{\mathcal{H}}%
\long\def\N{\mathcal{N}}%
\long\def\D{\mathcal{D}}%
\long\def\I{\mathcal{I}}%
\long\def\1{\boldsymbol{1}}%
\long\def\G{\mathcal{G}}%
\long\def\bPhi{\boldsymbol{\Phi}}%

\begin{abstract}
High-dimensional causal inference is often complicated by nuisance estimation errors that propagate into first-order bias in the target estimator. Density ratio estimation is central to many weighting-based causal and semiparametric procedures, but is typically optimized on its own, without accounting for how its estimation error affects the downstream inferential target.

We propose \emph{Augmented Projection Pursuit Density Ratio Estimation} (APPDRE), an outcome-augmented density-ratio learning framework tailored to causal inference. APPDRE adopts an additive projection-pursuit representation and jointly uses density-ratio and outcome information to select projection directions and basis functions relevant to downstream causal estimation. Its orthogonal greedy learning strategy with  global density-ratio refitting yields exact empirical balancing over the learned basis space.

We establish non-asymptotic convergence guarantees for density ratio estimation, with convergence exponents governed by the effective coordinate dimension rather than the ambient dimension and bounded away from zero. Under suitable conditions, outcome-guided score approximation and exact empirical balancing jointly enable second-order control of nuisance-induced bias. This yields root-$n$ normality and semiparametric efficiency without sample splitting, together with valid multiplier-bootstrap inference for both mean- and quantile-based causal targets.
\end{abstract}


\section{Introduction}\label{sec:intro}

Modern causal inference has expanded beyond the classical average treatment effect (ATE) to consider a broader range of treatment effects. Under the potential outcomes framework of \cite{Rubin1974Estimating}, many applications require richer characterizations of treatment effects, including quantile treatment effects (QTE), average dose--response functions (ADRF), and quantile dose--response functions (QDRF); see, for example, \cite{kennedyNonparametricMethodsDoubly2017,kallus2024ldml}.

A useful perspective is that many such causal targets can be formulated within a unified weighted M-estimation framework \cite{aiUnifiedFrameworkEfficient2021}.
Let $\X\in\mathbb R^p$ denote a vector of covariates, $T\in\mathcal T\subset\mathbb R$ a treatment, and $Y\in\mathbb R$ the observed outcome. Under consistency, unconfoundedness, and suitable overlap, a broad class of causal targets can be characterized as solutions to
\begin{equation}
\bt^*
:=
\argmin_{\bt\in\Theta}
\E\left[
r^*(T,\X)L\{Y-g(T;\bt)\}
\right],
\label{eq:loss_with_stabilized_weighting}
\end{equation}
where $\bt\in\Theta\subset\mathbb{R}^{d_{\theta}}$, $g(T;\bt)$ parameterizes the causal functional of interest, $L(\cdot)$ is a user-specified loss function and $r^*(T,\X)$ is a stabilized
weight. Different choices of the loss function correspond to different causal estimands.
For example, the squared loss, ${L}(u)=u^{2}/2$, yields mean-based estimands
such as the ATE and the ADRF, whereas the check loss,
${L}(u)=u\{\tau-\boldsymbol{1}(u<0)\}$ for $\tau\in(0,1)$,
yields quantile-based estimands such as the QTE and QDRF. This formulation highlights stabilized weights as a common nuisance component across a broad class of causal estimation problems \cite{aiUnifiedFrameworkEfficient2021}.

The stabilized weight $r^*(T,\X)$ plays a central role by reweighting the observed distribution of $(T,\X)$ toward a target distribution in which treatment and covariates are independent. It admits a density ratio representation,
\begin{equation}\label{eq:defn_stablized_weights}
    r^*(t,\x)
=
\frac{f_T(t)f_{\X}(\x)}{f_{T,\X}(t,\x)}
=
\frac{f_T(t)}{f_{T|\X}(t|\x)},
\end{equation}
where $f_{(\cdot)}$ denotes the corresponding marginal or conditional probability density functions.
This reweighting perspective is closely related to covariate balancing methods, which directly incorporate balance into weight construction \cite{imai2014covariate,zubizarreta2015stable,li2018balancing,zhao2019covariate}. The density ratio representation of stabilized weights naturally connects their estimation to density ratio estimation (DRE), making DRE an important nuisance-learning component of weighting-based causal and semiparametric inference.

Despite its fundamental importance, accurate density ratio estimation remains a challenging statistical problem, particularly in high-dimensional settings. Existing approaches include parametric, nonparametric, and neural-network-based methods. Parametric estimators are often computationally efficient and interpretable, but rely on correct specification of the density-ratio model; see, for example, \cite{liuChangepointDetectionTimeseries2013,liuSupportConsistencyDirect2017,nagumoDensityRatioEstimation2024}. To relax such assumptions, nonparametric methods based on divergence minimization and linear sieve approximations have been extensively studied, including KLIEP \cite{sugiyamaDirectImportanceEstimation2008}, uLSIF \cite{kanamoriLeastsquaresApproachDirect2009}, and related Bregman-divergence-based approaches \cite{sugiyamaDirectDensityratioEstimation2011,yamadaRelativeDensityRatioEstimation2013}, along with neural-network-based estimators \cite{namDirectDensityRatio2015,fangRethinkingImportanceWeighting2020,rhodesTelescopingDensityRatioEstimation2020}.

Two challenges motivate our approach. First, flexible density ratio estimation is subject to the curse of dimensionality. As the ambient dimension grows, fully nonparametric methods suffer from deteriorating convergence rates, sieve methods require increasingly rich basis expansions, and flexible neural-network estimators may require large samples. Second, when density ratio estimation is used for causal inference, most direct DRE methods focus on density-ratio fit itself rather than tailoring estimation to the downstream causal target. In causal estimation, the first-order impact of density ratio estimation error is determined by its interaction with outcome-related features relevant to the target parameter.

The first challenge motivates structured representations based on informative low-dimensional projections. Projection pursuit (PP) provides a natural framework by representing complex multivariate functions through a sequence of low-dimensional projections. By encouraging sparsity in the projection directions, we can further exploit the effective coordinate structure of the target function. Projection pursuit has a long history in statistics \cite{friedmanProjectionPursuitAlgorithm1974,huberProjectionPursuit1985}, with applications to regression \cite{friedmanProjectionPursuitRegression1981,zhan2022ensemble}, classification \cite{leeProjectionPursuitExploratory2005,dasilvaProjectionPursuitForest2021}, and density estimation \cite{friedmanProjectionPursuitDensity1984,aladjem2005projection}. More recently, projection pursuit has been applied to density ratio estimation \cite{wang2025projection}, providing a structured approach to high-dimensional DRE.

The second challenge motivates the use of outcome information in density-ratio learning. In causal inference, covariates may play different roles in treatment assignment and outcome prediction, including confounders, instrumental variables, prognostic variables, and irrelevant covariates. These heterogeneous roles give rise to potentially distinct but overlapping structures in the density ratio and the conditional outcome function. By jointly exploiting density-ratio and outcome information, we seek to learn a basis space that captures both shared and target-specific structures, with particular emphasis on features relevant to causal estimation. Balancing features that approximate the bias-relevant score can reduce the first-order bias induced by density-ratio estimation. To address both challenges, we propose \emph{Augmented Projection Pursuit Density Ratio Estimation} (APPDRE), which combines sparse additive projection pursuit, outcome-guided basis selection, and global density-ratio refitting.

\subsection{Related Work and Our Contributions}

Our work connects density ratio estimation, projection pursuit, and semiparametric causal inference. Our main contributions are as follows.

\begin{itemize}

\item
We develop an \emph{outcome-augmented density-ratio learning framework tailored to causal inference}. Existing direct DRE methods primarily focus on estimating the density ratio itself \cite{sugiyamaDirectImportanceEstimation2008,kanamoriLeastsquaresApproachDirect2009,namDirectDensityRatio2015,rhodesTelescopingDensityRatioEstimation2020}. In contrast, APPDRE incorporates both density-ratio and outcome information into the construction of projection directions and basis functions, allowing representation learning to account for the downstream causal estimation target. We further establish a theoretical connection between outcome prediction and the approximation of bias-relevant scores, providing a statistical justification for outcome-guided representation learning.

\item
We develop an \emph{additive projection-pursuit framework for density ratio estimation}, building on orthogonal greedy approximation and additive projection-pursuit regression \cite{siegel2022OptimalConvergenceRates,zhan2022ensemble}. Compared to the multiplicative projection-pursuit density ratio estimator proposed in \cite{wang2025projection}, our framework sequentially expands an additive ridge-function basis and globally refits the density ratio over the selected space. The additive representation enables flexible density-ratio approximation, while global refitting yields exact empirical balancing over the learned space.

\item
We establish \emph{non-asymptotic convergence guarantees for high-dimensional projection-pursuit density ratio estimation}. Conventional nonparametric DRE methods generally suffer from increasingly unfavorable dimensional dependence \cite{sugiyamaDirectImportanceEstimation2008,kanamoriLeastsquaresApproachDirect2009,sugiyamaDirectDensityratioEstimation2011}. Our analysis yields convergence rates whose polynomial exponents depend on the effective coordinate dimension rather than the ambient dimension and remain bounded away from zero across effective dimensions. The ambient dimension enters the statistical complexity only through logarithmic terms. These results demonstrate how the additive projection-pursuit structure mitigates the curse of dimensionality.

\item
We develop an \emph{alternative approach to debiased causal inference through outcome-guided representation learning and empirical balancing}. Existing studies have established the role of balancing in efficient and debiased causal inference \cite{chan2016globally,athey2018approximate,tan2020model}, including the use of outcome information to guide the choice of balancing functions \cite{ning2020robust,fan2023optimal}. APPDRE extends this perspective by adaptively learning a nonlinear balancing space. Complementing orthogonal-score-based methods \cite{chernozhukov2018double}, our approach retains the original weighted M-estimation formulation while achieving second-order control of nuisance-induced bias under suitable conditions. We establish asymptotic linearity, root-$n$ normality, semiparametric efficiency without sample splitting, and valid multiplier-bootstrap inference for both mean- and quantile-based causal targets.

\end{itemize}

\subsection{Organization of this paper}
The remainder of this paper is organized as follows. 
Section~\ref{sec:appdre_method} introduces APPDRE, including its statistical motivation and algorithmic formulation.
Section~\ref{sec:theory_density_ratio} establishes convergence guarantees for density ratio estimation, Section~\ref{sec:outcome_regression_and_omega_approximation} develops outcome and bias-relevant-score approximation theory, and Section~\ref{sec:semiparametric_inference} establishes semiparametric inference and multiplier-bootstrap validity.
Section~\ref{sec:body_proofs} presents the main proofs, Section~\ref{sec:simulation} reports the numerical studies, and Section~\ref{sec:discussion} concludes. 
Additional technical results are provided in the Supplementary Material \cite{appdreSupplement}.

\section{Augmented Projection Pursuit Density Ratio Estimation}
\label{sec:appdre_method}

In this section, we introduce APPDRE for causal inference. We first formulate the density ratio estimation problem and introduce the additive projection-pursuit representation for high-dimensional function learning. We then motivate the incorporation of outcome information into basis construction and present the resulting augmented orthogonal greedy algorithm.

\subsection{Density Ratio Estimation and Stabilized Weighting}
\label{subsec:dre_stabilized_weight}

Density ratio estimation aims to estimate the ratio between two probability distributions without separately estimating their densities. 
Let $P$ and $Q$ be probability distributions on a common measurable space, and suppose that $P$ is absolutely continuous with respect to $Q$. The target density ratio is $r^*(\z)=(dP/dQ)(\z)$.
When $P$ and $Q$ admit densities $p$ and $q$ with respect to a common dominating measure, this reduces to $r^*(\z)=p(\z)/q(\z)$.

Throughout the paper, we adopt the least-squares density ratio estimation framework \cite{sugiyamaDensityRatioEstimation2012,kanamoriLeastsquaresApproachDirect2009}. For a measurable function $h$, write
\(
P(h):=\int h(\z)\,dP(\z),
\,
Q(h):=\int h(\z)\,dQ(\z).
\)
Assuming $r^*\in L^2(Q)$, define, for $r\in L^2(Q)$,
\begin{equation*}
\mathcal L_r(r) := \frac12 Q(r^2)-P(r).
\end{equation*}
Since $P(r)=Q(r^*r)$, we have $\mathcal L_r(r)-\mathcal L_r(r^*) = \|r-r^*\|_{L^2(Q)}^2/2$, so $r^*$ is the unique $L^2(Q)$ minimizer.

Suppose that $\{\z_i^p\}_{i=1}^{n_p}\overset{\mathrm{i.i.d.}}{\sim} P$ and $\{\z_i^q\}_{i=1}^{n_q}\overset{\mathrm{i.i.d.}}{\sim} Q$ with the two samples independent.
Let $P_{n_p}(h) := \sum_{i=1}^{n_p}h(\z_i^p)/n_p$ and $Q_{n_q}(h) := \sum_{i=1}^{n_q}h(\z_i^q)/n_q$ denote the empirical measures. The  empirical ratio loss is
$\widehat{\mathcal L}_{r,n}(r) := Q_{n_q}(r^2)/2-P_{n_p}(r).$

We now specialize this formulation to stabilized weighting in causal inference.
 Let $\z=(t,\x)$, $P=P_T\otimes P_X$ and $Q=P_{T,X}$. Equivalently, $p(t,\x)=f_T(t)f_X(\x)$ and $q(t,\x)=f_{T,X}(t,\x)$. Then the stabilized weight in \eqref{eq:defn_stablized_weights} is precisely the density ratio
\[
r^*(t,\x) = \frac{f_T(t)f_X(\x)}{f_{T,X}(t,\x)} = \frac{d(P_T\otimes P_X)}{dP_{T,X}}(t,\x).
\]

Let $\Z=(T,\X)\in\mathbb R^d$, with $d=p+1$ in this scalar-treatment setting, and write $O=(Y,T,\X)=(Y,\Z)$. Suppose the observed causal sample is $\mathcal D_n = \{O_i=(Y_i,T_i,\X_i)\}_{i=1}^n \overset{\mathrm{i.i.d.}}{\sim}P_O$. Let $\mathbb P_n$ denote the empirical measure of the full observations $O_1,\ldots,O_n$. For a measurable function $h(t,\x)$, define $Q_n(h) := \sum_{i=1}^n h(T_i,\X_i)/n$ for the empirical joint distribution of $(T,\X)$. Let $P_{n,T}$ and $P_{n,X}$ denote the empirical marginal distributions of $T$ and $\X$, respectively. Although an independent sample from $P_T\otimes P_X$ is not observed, its natural empirical analogue is the product empirical measure, $P_{n,\otimes} := P_{n,T}\otimes P_{n,X}$, so that
\begin{equation}
P_{n,\otimes}(h) = \frac1{n^2}\sum_{i=1}^n \sum_{j=1}^n h(T_i,\X_j).
\label{eq:product_marginal_vstat}
\end{equation}
Accordingly, the empirical density-ratio loss used for stabilized weight learning is
\begin{equation}
\widehat{\mathcal L}_{r,n}^{\otimes}(r) := \frac12Q_n(r^2)-P_{n,\otimes}(r).
\label{eq:causal_empirical_ratio_loss}
\end{equation}

The least-squares formulation provides a common foundation for general density ratio estimation and stabilized weight learning in causal inference. We next introduce an additive projection-pursuit representation for flexible density ratio estimation in high-dimensional settings.

\subsection{Additive Projection Pursuit Representation}
\label{subsec:additive_projection_representation}

To model high-dimensional functions, we consider the additive projection-pursuit representation
\[
f(\z)\approx\sum_{k=1}^{K}f_k(\a_k^\top\z),\qquad
\a_k\in\mathcal A:=\{\a\in\mathbb R^d:\|\a\|_2=1\},
\]
where $f:\mathbb R^d\to\mathbb R$ is a multivariate function and each $f_k$ is a univariate ridge component along the projection direction $\a_k$.
This representation reduces multivariate function learning to a sequence of one-dimensional ridge components. Moreover, when the target function depends primarily on a subset of the original coordinates, sparse projection directions allow the univariate ridge components to capture this dependence using only a few coordinates.

Additive projection-pursuit expansions provide flexible approximations to broad classes of multivariate functions under suitable regularity conditions \cite{Petrushev1998ApproximationbyRidge,Aliev2020Arepresentation}, while classical projection-pursuit regression provides a constructive framework for learning the components sequentially \cite{friedmanProjectionPursuitRegression1981}.

For computation, each ridge component is approximated by a finite collection of shifted activation functions along a common direction. Specifically, we write
\begin{equation}
\varphi(\z;\mathbf w,\a,\mathbf b)
:=
\sum_{j=1}^{J_n}
w_j\sigma_s(\a^\top\z+b_j),
\label{eq:ridge_component}
\end{equation}
where \(\mathbf w=(w_1,\ldots,w_{J_n})^\top\), $\mathbf b=(b_1,\ldots,b_{J_n})^\top$, \(b_j\in[-2,2]\),  \(\sigma_s\) is an activation function indexed by the smoothness parameter \(s\), and \(J_n\) may increase with the sample size. At iteration \(k\), \(\varphi(\z;\mathbf w_k,\a_k,\mathbf b_k)\) provides a finite-dimensional approximation to the ridge component \(f_k(\a_k^\top\z)\).

\subsection{Motivation for Outcome-Augmented Projection Pursuit}
\label{subsec:motivation_augmented_ratio}

We begin by examining how density-ratio estimation error enters the causal estimating equation. Define the score contribution associated with \eqref{eq:loss_with_stabilized_weighting} by
\begin{equation}
    \psi(O;\bt) := -\nabla_{\bt}g(T;\bt)\dot L\{Y-g(T;\bt)\},
    \label{eq:causal_estimating_score}
\end{equation}
where $\dot L$ denotes differentiation with respect to the residual argument, interpreted as a measurable subgradient for the quantile check loss. Recall $\Z=(T,\X)$ and define the conditional bias-relevant score
\(\omega(\Z) := \E\{\psi(O;\bt^*)\mid\Z\}.\)

Under the population first-order condition $\E\{r^*(\Z)\psi(O;\bt^*)\}=0$, replacing $r^*$ by a generic approximation $\widetilde r$ induces a score bias
\begin{equation*}
    B(\widetilde r):=\E\{\widetilde r(\Z)\psi(O;\bt^*)\}
    = \E[\{\widetilde r(\Z)-r^*(\Z)\}\omega(\Z)].
\end{equation*}
Thus, the impact of density ratio estimation error depends not only on its magnitude but also on its alignment with the bias-relevant score $\omega$.

Suppose $v_j$ approximates the $j$th component $\omega_j$ of $\omega$ and is balanced by $\widetilde r$ at the population level, i.e., $\E[\{\widetilde r(\Z)-r^*(\Z)\}v_j(\Z)]=0$. Then, by the Cauchy--Schwarz inequality, the $j$th component of the bias satisfies
\begin{equation*}
    |B_j(\widetilde r)| = \left|\E[\{\widetilde r(\Z)-r^*(\Z)\}\{\omega_j(\Z)-v_j(\Z)\}]\right|
    \leq \|\widetilde r-r^*\|_Q\,\|\omega_j-v_j\|_Q.
\end{equation*}
Balancing a score approximation thus turns the first-order bias into a second-order remainder. This motivates two complementary objectives: learning a basis space that approximates $\omega$ well and enforcing balance over the learned space.

The first objective calls for more than a good approximation of the density ratio, since the covariates can play different roles in treatment assignment and outcome prediction.  In a typical setting, confounders are relevant to both treatment assignment and outcome prediction, instrumental variables primarily to treatment assignment, prognostic variables primarily to outcome prediction, and irrelevant variables to neither. Consequently, the density ratio and the conditional outcome function may exhibit distinct but overlapping effective coordinate structures. A density-ratio loss guides basis selection toward treatment-related structures but does not explicitly account for their relevance to score approximation or encourage the learning of additional outcome-specific structures.

Directly incorporating $\omega$ into basis selection would generally require preliminary estimation of the unknown causal parameter as well as the associated conditional score. Outcome regression offers a natural alternative, as the conditional outcome function and the bias-relevant score share common structures in many statistical models. For mean-based targets, the dependence of $\omega$ on $\X$ is entirely determined by the conditional mean. For quantile-based targets, the conditional quantile and $\omega$ can depend on the same underlying covariate structure, as in classical location-shift and structured location-scale models \cite{koenker1978quantiles,koenker1982heteroscedasticity}. This motivates a joint basis selection criterion that combines the density-ratio loss with an outcome regression loss, providing an additional incentive to capture outcome-relevant structures, particularly those shared by the density ratio and the outcome function.

To address the second objective, we adopt an orthogonal greedy learning strategy \cite{siegel2022OptimalConvergenceRates,zhan2022ensemble,barron2008approximation}, which sequentially expands the selected basis space while globally refitting the estimator over all previously selected components. A key advantage of this strategy is that, under the least-squares density-ratio loss, unpenalized global refitting yields exact empirical balancing over the learned basis space.

Combining outcome-guided basis selection with orthogonal greedy learning leads to APPDRE, whose algorithm is presented in the next subsection.

\subsection{Augmented Orthogonal Greedy Algorithm}
\label{subsec:augmented_orthogonal_greedy}

To formulate the joint basis selection criterion, we first introduce the outcome loss.
For a generic measurable outcome function $m$, define $\mathcal L_m(m):=\E[L\{Y-m(\Z)\}]$, where the expectation is taken under the joint law of $(Y,\Z)$. We use the same residual loss $L$ as in the causal target \eqref{eq:loss_with_stabilized_weighting}. Let $m^*\in\argmin_m\mathcal L_m(m)$. For squared loss, $L(u)=u^2/2$ and $m^*(\Z)=\E(Y\mid\Z)$; for the quantile check loss, $L(u)=\rho_\tau(u)=u\{\tau-\boldsymbol{1}(u<0)\}$ and $m^*(\Z)$ is the conditional $\tau$-quantile of $Y$ given $\Z$.
Suppose that outcome observations are available with the $Q$-sample, so that $(Y_i^q,\Z_i^q)$ are observed for $i=1,\ldots,n_q$. The empirical outcome loss is
\begin{equation}
\widehat{\mathcal L}_{m,n}(m):=\frac{1}{n_q}\sum_{i=1}^{n_q}L\{Y_i^q-m(\Z_i^q)\}.
\label{eq:empirical_outcome_loss}
\end{equation}
In the causal specialization, $n_q=n$ and $(Y_i^q,\Z_i^q)=(Y_i,(T_i,\X_i))$.

Starting from $\widehat{\mathcal V}_0=\{0\}$ and $r_0=m_0=0$, APPDRE proceeds iteratively, alternating between joint basis selection and separate global refitting of the density ratio and outcome function over the enlarged space.
At iteration $k$, suppose that the preceding iterations have selected directions $\widehat{\a}_1,\ldots,\widehat{\a}_{k-1}$ and corresponding shift vectors $\widehat{\mathbf b}_1,\ldots,\widehat{\mathbf b}_{k-1}$. Define the current selected basis space by
\begin{equation*}
\widehat{\mathcal V}_{k-1}
:=
\operatorname{span}
\left\{
\sigma_s(\widehat{\a}_c^\top\z+\widehat b_{c,j})
:
c=1,\ldots,k-1,\;
j=1,\ldots,J_n
\right\}.
\end{equation*}
Let $r_{k-1}$ and $m_{k-1}$ denote the global empirical density-ratio and outcome refits over $\widehat{\mathcal V}_{k-1}$, respectively. In the causal implementation, the density-ratio loss $\widehat{\mathcal L}_{r,n}$ is replaced by $\widehat{\mathcal L}_{r,n}^{\otimes}$ from \eqref{eq:causal_empirical_ratio_loss}.

\paragraph*{Greedy basis selection}
Recall the ridge component $\varphi(\z;\mathbf w,\a,\mathbf b)$ in \eqref{eq:ridge_component}. Let $\eta>0$ be an augmentation parameter controlling the contribution of outcome information during basis construction. Given the current refits $r_{k-1}$ and $m_{k-1}$, the next projection direction and its associated shifted basis functions are selected by solving
\begin{equation*}
\begin{aligned}
(\widetilde{\bb}_k,\widetilde{\bg}_k,\widehat{\a}_k,\widehat{\mathbf b}_k)
=
\argmin_{\substack{\bb,\bg\in\mathbb R^{J_n},\,\a\in\mathcal A\\\mathbf b\in[-2,2]^{J_n}}}
\Big\{&
\widehat{\mathcal L}_{r,n}
\big(
r_{k-1}+\varphi(\cdot;\bb,\a,\mathbf b)
\big)
\\
&+
\eta\,
\widehat{\mathcal L}_{m,n}
\big(
m_{k-1}+\varphi(\cdot;\bg,\a,\mathbf b)
\big)
+
P_\lambda(\a,\bb,\bg)
\Big\},
\end{aligned}
\end{equation*}
where
\(
P_\lambda(\a,\bb,\bg)
:=
\lambda_1\|\a\|_1
+
\lambda_2\|\bb\|_1
+
\lambda_3\|\bg\|_1.
\)
The penalty on $\a$ encourages sparse projection directions, allowing the learned representation to exploit the effective coordinate structures of the target functions, while the penalties on $\bb$ and $\bg$ regularize the ridge coefficients during basis selection.

The density-ratio and outcome components share the candidate direction $\a$ and shift vector $\mathbf b$, but use separate coefficient vectors $\bb$ and $\bg$. Directions that improve both density-ratio and outcome approximation can contribute to both components of the joint criterion, while target-specific directions can be selected through their respective losses. The temporary coefficients $\widetilde{\bb}_k$ and $\widetilde{\bg}_k$ are used only for basis selection and are discarded thereafter, so outcome information influences the learned representation without changing the density-ratio estimation target.

\paragraph*{Global refitting over the enlarged space}
After selecting the new basis block, enlarge the selected space to
\begin{equation*}
\widehat{\mathcal V}_k
:=
\widehat{\mathcal V}_{k-1}
+
\operatorname{span}
\left\{
\sigma_s(\widehat{\a}_k^\top\z+\widehat b_{k,j})
:
j=1,\ldots,J_n
\right\}.
\end{equation*}
The density ratio and outcome function are then globally refitted over the enlarged space by minimizing their respective empirical losses:
\begin{equation}
r_k
\in
\argmin_{r\in\widehat{\mathcal V}_k}
\widehat{\mathcal L}_{r,n}(r),
\qquad
m_k
\in
\argmin_{m\in\widehat{\mathcal V}_k}
\widehat{\mathcal L}_{m,n}(m).
\label{eq:orthogonal_refit}
\end{equation}

Whenever the unpenalized density-ratio refitting problem in \eqref{eq:orthogonal_refit} is well posed, its first-order condition yields
\begin{equation}
Q_{n_q}(r_kv)
=
P_{n_p}(v),
\qquad
v\in\widehat{\mathcal V}_k.
\label{eq:general_empirical_balance}
\end{equation}
In the causal specialization, the corresponding relation is
\(
Q_n(r_kv)
=
P_{n,\otimes}(v),
\,
v\in\widehat{\mathcal V}_k.
\)
Thus, the globally refitted density ratio exactly balances every function in the learned basis space.

The proposed framework also accommodates general density ratio estimation without outcome information. Setting $\eta=0$ and omitting the outcome-related coefficients, penalties, and refitting steps yields Ratio-only Projection Pursuit Density Ratio Estimation (RPPDRE), which retains the exact empirical balancing property.

\section{Convergence Theory for Density Ratio Estimation}
\label{sec:theory_density_ratio}

We study the convergence of additive projection-pursuit density ratio estimation in the general two-sample setting, where independent samples are drawn from $P$ and $Q$. We establish a non-asymptotic population-risk bound and derive an effective-dimensional convergence rate for APPDRE and its ratio-only special case, RPPDRE.

\subsection{Approximation Framework and Greedy Path}

Throughout this section, let
$\mathcal Z\subseteq\mathbb B_1^d$, where
$\mathbb B_1^d$ is the Euclidean unit ball.
We consider the activation $\sigma_s(u)=(u)_+^s$ for a fixed integer $s\ge1$, and set $n=n_p\wedge n_q$.
For $S\subseteq[d]$, define
$\mathcal A(S)=\{\a\in\mathcal A:\operatorname{supp}(\a)\subseteq S\}$
and the coordinate-restricted ridge dictionary
\[
\mathrm{Dic}_n^s(S)
=\left\{\varphi(\cdot;\mathbf w,\a,\mathbf b):
\a\in\mathcal A(S),\ b_j\in[-2,2],\
\|\mathbf w\|_1\le1\right\},
\]
where $\varphi$ and $\mathcal A$ were introduced in
Section~\ref{sec:appdre_method}.
Let $B_1(\mathcal D)$ denote the uniform-norm closure of the
absolutely convex hull of a dictionary $\mathcal D$, and define
\[
A_1(\mathcal D)=\bigcup_{c>0}cB_1(\mathcal D),\qquad
\|h\|_{A_1(\mathcal D)}
=\inf\{c>0:h\in cB_1(\mathcal D)\}.
\]
Write $B_s=\sup_{|u|\le3}|\sigma_s(u)|$ and
$\mathbb D_n^s(S)=B_s^{-1}\mathrm{Dic}_n^s(S)$.
Every element of $\mathbb D_n^s(S)$ is bounded in absolute value
by one on $\mathcal Z$. In particular,
\(\|h\|_\infty\le B_s\|h\|_{A_1\{\mathrm{Dic}_n^s(S)\}}\).
For any probability measure $\mu$, write
$\|f\|_\mu^2=\int f^2\,d\mu$, and let
$\|f\|_{n_q}^2=Q_{n_q}(f^2)$.

Since projection directions are selected adaptively, the learned space $\widehat{\mathcal V}_{k_n}$ is random rather than a fixed sieve. Our analysis imposes two conditions on the realized greedy path: a bound on its coordinate envelope and a sufficient number of ratio-effective iterations.

\begin{assumption}[Active-coordinate envelope]
\label{ass:active_coordinate_envelope}
Let $S_r^*\subseteq[d]$ be a nonempty deterministic reference coordinate set for approximating the target density ratio $r^*$. Let $\widehat S_k:=\bigcup_{j=1}^k\operatorname{supp}(\widehat\a_j)$ and $S_{r,k}^{\mathrm{env}}:=S_r^*\cup\widehat S_k$. There exist $\ell\in\{|S_r^*|,\ldots,d\}$ and $\delta_{S,n}\to0$ such that $\mathcal E_{S,n}:=\{|S_{r,k_n}^{\mathrm{env}}|\le\ell\}$ satisfies $\P(\mathcal E_{S,n})\ge1-\delta_{S,n}$.
\end{assumption}

\begin{remark}[Interpretation of the active-coordinate envelope]
\label{rem:active_coordinate_envelope}
The envelope bound $\ell$ controls the total number of distinct coordinates in the reference set $S_r^*$ and along the learned greedy path. The reference set reflects the effective coordinate structure of $r^*$, while the learned path in APPDRE also accounts for outcome-relevant structures. The envelope condition does not require exact recovery of $S_r^*$. Taking $\ell=d$ makes the condition hold automatically. Sufficient conditions for structured targets are discussed in Supplement~\SuppPathRegularitySufficientSection{}.
\end{remark}

We also require that a nonvanishing fraction of the selected directions remain sufficiently informative for density-ratio approximation.

\begin{assumption}[Aggregate weak-greedy selection for the density-ratio score]
\label{ass:weak_greedy_selection}

There exist fixed constants $\gamma_r,\pi_r\in(0,1]$. At iteration $j$,
define the temporary ratio increment
$ \widetilde\varphi_{r,j} := \varphi(\cdot;\widetilde{\bb}_j,\widehat\a_j,\widehat{\mathbf b}_j), $
and, whenever $\|\widetilde\varphi_{r,j}\|_{n_q}>0$, let
$ \widehat d_j := {\widetilde\varphi_{r,j}} /{(B_s\|\widetilde{\bb}_j\|_1)}.$ %
Define
\begin{equation*}
\begin{aligned}
\mathcal I_r(k) := \Bigg\{ 1\le j\le k:\ 
&\|\widetilde\varphi_{r,j}\|_{n_q}>0,\\
\quad &\bigl| P_{n_p}\widehat d_j - Q_{n_q}(r_{j-1}\widehat d_j) \bigr| 
\ge \gamma_r \sup_{d\in\mathbb D_{n}^s([d])} \bigl| P_{n_p}d-Q_{n_q}(r_{j-1}d) \bigr| \Bigg\}.
\end{aligned}
\end{equation*}
There exists a sequence $\delta_{G,n}\to0$ such that $\mathcal E_{G,n}:=\{|\mathcal I_r(k_n)|\ge\pi_r k_n\}$
satisfies
$\P(\mathcal E_{G,n})\ge1-\delta_{G,n}$.
\end{assumption}

\begin{remark}[Aggregate weak-greedy selection]
\label{rem:weak_greedy_selection}
Assumption~\ref{ass:weak_greedy_selection} requires ratio-effective selection at a fixed fraction of the iterations, allowing APPDRE to prioritize outcome approximation at other iterations. Global ratio refitting over nested spaces ensures monotonicity of the empirical ratio loss throughout the greedy path. Consequently, $\gamma_r$ and $\pi_r$ affect constants but not the greedy exponent. Moreover, on $\mathcal E_{S,n}$, $\mathbb D_n^s(S_{r,k_n}^{\mathrm{env}})\subseteq\mathbb D_n^s([d])$, so the weak-greedy inequality also holds at the ratio-effective iterations when the supremum is restricted to the realized envelope.
\end{remark}

We further assume that unrestricted ratio refitting is well posed. Specifically, suppose that, for every $k\le k_n$, $Q_{n_q}(v^2)=0 \Longrightarrow P_{n_p}v=0$ for all $v\in\widehat{\mathcal V}_k$. Then the empirical ratio objective is bounded below on the learned space, a global minimizer $r_k$ exists, and the empirical balancing property \eqref{eq:general_empirical_balance} holds.

\subsection{Statistical Convergence Rate}
\label{subsec:ratio_statistical_rate}

We establish a non-asymptotic population-risk bound for the final density-ratio estimator $\widehat r_{k_n}=T_{t_n}(r_{k_n})$, where $T_t(u)=\max\{0,\min(u,t)\}$ and $t_n$ is a deterministic truncation level.

Define the greedy approximation exponent $\rho_\ell:=1+(2s+1)/\ell$. The following theorem characterizes the population risk through approximation by arbitrary functions in the atomic space $A_1\{\mathrm{Dic}_n^s(S_r^*)\}$.

\begin{theorem}[Non-asymptotic population risk]
\label{thm:nonasymptotic_convergence_rate}
Suppose Assumptions~\ref{ass:active_coordinate_envelope} and~\ref{ass:weak_greedy_selection} hold and the unpenalized ratio refits are well posed. Assume that $0\le r^*\le M_r<\infty$, and let $t_n\ge M_r\vee1$ be deterministic. Then
\begin{equation}
\begin{aligned}
\E\|\widehat r_{k_n}-r^*\|_Q^2
\le C\Bigg[&
\inf_{h\in A_1\{\mathrm{Dic}_n^s(S_r^*)\}}
\Big\{\|h-r^*\|_Q^2\\
&\quad+\|h\|_{A_1\{\mathrm{Dic}_n^s(S_r^*)\}}^2
k_n^{-\rho_\ell}\{\log(ek_n)\}^{\rho_\ell}\Big\}\\
&+\frac{t_n^2\mathfrak D_n}{n}
+\E[\Gamma_{n,+}\wedge t_n^2]
+t_n^2(\delta_{S,n}+\delta_{G,n})\Bigg],
\end{aligned}
\label{eq:ratio_clipping_population_risk}
\end{equation}
where
\begin{align*}
\mathfrak D_n &= k_nJ_n\ell\log(e k_nJ_n\ell)\log(en t_n)+\log\binom d\ell+\log(en),\\
\Gamma_n &= P_{n_p}(r_{k_n}-t_n)_+-t_nQ_{n_q}(r_{k_n}-t_n)_+,\quad
\Gamma_{n,+}=[\Gamma_n]_+.
\end{align*}
The constant $C$ may depend on $s,\ell,M_r,\gamma_r,\pi_r$ and the entropy constants, but not on $n,k_n,J_n,t_n,d$, or the choice of comparator $h$.
\end{theorem}

The oracle bound yields explicit convergence rates under suitable approximation conditions on the target density ratio. Consider the ridge function class
\[
\mathcal M_s(S):=\left\{\sum_{m\ge1}f_m(\a_m^\top\z):\a_m\in\mathcal A(S),\ f_m\in\mathrm{TV}_s[-1,1]\right\},
\]
where $\mathrm{TV}_s[-1,1]$ denotes the class of univariate functions whose $s$th derivatives have bounded total variation.
Here and throughout, $a_n\asymp b_n$ up to logarithmic factors means that $b_n\{\log(en)\}^{-c}\lesssim a_n\lesssim b_n\{\log(en)\}^{c}$ for some fixed constant $c\ge0$.

\begin{corollary}[Effective-dimensional convergence rate]
\label{cor:convergence_rate_of_rhat}
Suppose the conditions of Theorem~\ref{thm:nonasymptotic_convergence_rate} hold, with fixed envelope size $\ell$ and uniformly bounded ratio-bound, greedy, and entropy constants. Assume that $r^*\in\mathcal M_s(S_r^*)$ admits a representation $r^*(\z)=\sum_{m\ge1}f_m(\a_m^\top\z)$ satisfying $\sum_{m\ge1}\{\|f_m\|_\infty+\mathrm{TV}\{f_m^{(s)}\}\}\le C$ for some fixed constant $C<\infty$. Define $\alpha_r:=\rho_\ell/(1+\rho_\ell)$ and choose
\[
t_n\asymp\log(en),\qquad k_n\asymp n^{1/(1+\rho_\ell)},\qquad J_n\asymp1,
\]
where the orders of $k_n$ and $J_n$ are specified up to logarithmic factors and $t_n\ge M_r\vee1$ eventually.
Suppose further that $\log d=O(n^{1-\alpha_r})$, $\delta_{S,n}+\delta_{G,n}=O(n^{-\alpha_r})$, and that there exists a deterministic sequence $L_n=O(\log(en))$ such that
\begin{equation}
\P\left\{\max_{1\le i\le n_p}(r_{k_n}(\z_i^p)-t_n)_+>L_n\right\}
=O(n^{-\alpha_r}).
\label{eq:ratio_upper_tail_condition}
\end{equation}
Then, for some finite constant $q>0$,
\begin{equation}
\E\|\widehat r_{k_n}-r^*\|_Q^2
=O\left\{n^{-\alpha_r}\log^q(en)\right\},
\qquad \alpha_r=\frac{\ell+2s+1}{2\ell+2s+1}.
\label{eq:ratio_population_rate}
\end{equation}
\end{corollary}

Under the representation and summability conditions of Corollary~\ref{cor:convergence_rate_of_rhat}, more general tuning choices $k_n\asymp n^u$ and $J_n\asymp n^v$ up to logarithmic factors, where $u>0$, $v\ge0$, and $u+v<1$, yield the polynomial convergence exponent $\alpha_r(u,v):=\min\{\rho_\ell u,1-u-v\}$ under the corresponding control of the remaining risk terms. For a given $v$, this exponent is maximized at $u=(1-v)/(1+\rho_\ell)$, and its overall maximum is attained at $v=0$, as in Corollary~\ref{cor:convergence_rate_of_rhat}. The more general tuning regime allows additional flexibility when density ratio estimation is used for downstream causal inference.

\begin{remark}[Role of the coordinate envelope]
\label{rem:curse_of_dimensionality}
For each fixed envelope size $\ell$, the convergence exponent $\alpha_r$ is determined by $\ell$, while the ambient dimension $d$ enters the statistical complexity through $\log\binom d\ell$. In particular, $\alpha_r>1/2$ for every finite $\ell$, and $\alpha_r\to1/2$ as $\ell\to\infty$ for fixed $s$. Thus, the polynomial convergence exponent remains bounded away from zero as the effective dimension increases. The Supplement extends these convergence guarantees to more general function classes, including projected H\"older functions.
\end{remark}

Compared to the multiplicative projection-pursuit DRE approach of \cite{wang2025projection}, our framework uses additive ridge expansions with orthogonal greedy learning and global refitting. Our analysis shows how projection pursuit mitigates the curse of dimensionality through univariate ridge approximation, yielding a convergence exponent that depends on the effective coordinate dimension rather than the ambient dimension and remains bounded away from zero. The Supplement extends these convergence results to the product-marginal sampling scheme arising in causal inference.

\section{Outcome-Guided Representation and Bias-Relevant Score Approximation}
\label{sec:outcome_regression_and_omega_approximation}

We now turn to the causal setting and investigate the role of outcome augmentation in APPDRE. We first establish convergence guarantees for the outcome estimator and then show how outcome prediction contributes to the approximation of the bias-relevant score within the shared learned space.

\subsection{Outcome Approximation by the Learned Representation}
\label{subsec:outcome_representation}

We first establish an empirical convergence rate for the outcome estimator. Let $\mathcal R(u;\z):=\E[L\{Y-u\}\mid\Z=\z]$ denote the conditional risk, so that the outcome target introduced in Section~\ref{subsec:augmented_orthogonal_greedy} satisfies $m^*(\z)\in\arg\min_u\mathcal R(u;\z)$ for $Q$-almost every $\z$.

For a convex residual loss $L$, recall that the empirical outcome loss in \eqref{eq:empirical_outcome_loss} reduces to $\widehat{\mathcal L}_{m,n}(m)=\mathbb P_n L\{Y-m(\Z)\}$ in the causal setting. At each refitting stage, we assume that $m_j$ is a measurable exact global minimizer of this loss over $\widehat{\mathcal V}_j$.

Define the empirical outcome score $\widehat{\mathfrak S}_{L,j}(v):=n^{-1}\sum_{i=1}^n\xi_{L,j,i}v(\Z_i)$, where $\xi_{L,j,i}\in\partial L\{Y_i-m_j(\Z_i)\}$ are measurable residual subgradients chosen to satisfy the KKT condition $\widehat{\mathfrak S}_{L,j}(v)=0$ for all $v\in\widehat{\mathcal V}_j$.

Write $\|f\|_2^2:=Q(f^2)$ and $\|f\|_n^2:=Q_n(f^2)$. At iteration $j$, let $\widetilde\varphi_{m,j}:=\varphi(\cdot;\widetilde{\bg}_j,\widehat\a_j,\widehat{\mathbf b}_j)$ denote the temporary outcome increment. Whenever $\|\widetilde\varphi_{m,j}\|_n>0$, define the scaled dictionary atom $\widehat d_j^{\,m}:=\widetilde\varphi_{m,j}/(B_s\|\widetilde{\bg}_j\|_1)\in\mathbb D_n^s([d])$.

\begin{assumption}[Outcome path regularity]
\label{ass:outcome_path_regularity}
We impose the following outcome-specific path and score conditions alongside those used in the ratio analysis.

\noindent\textup{(i)} \emph{Joint active-coordinate envelope.}
Let $S_m^*\subseteq[d]$ be a nonempty deterministic reference coordinate set for approximating the outcome target $m^*$. Define $S_{rm,k}^{\mathrm{env}}:=S_r^*\cup S_m^*\cup\widehat S_k$. There exist $\ell\in\{|S_r^*\cup S_m^*|,\ldots,d\}$ and a deterministic sequence $\delta_{S,m,n}\to0$ such that $\mathcal E_{S,m,n}:=\{|S_{rm,k_n}^{\mathrm{env}}|\le\ell\}$ satisfies $\P(\mathcal E_{S,m,n})\ge1-\delta_{S,m,n}$.

\par\smallskip\noindent\textup{(ii)} \emph{Aggregate weak-greedy selection for the outcome score.}
There exist fixed constants $\gamma_m,\pi_m\in(0,1]$. Define
\begin{equation*}
\mathcal I_{m,L}(k):=\Bigg\{1\le j\le k:\ 
\|\widetilde\varphi_{m,j}\|_n>0,\,
\bigl|\widehat{\mathfrak S}_{L,j-1}(\widehat d_j^{\,m})\bigr|
\ge\gamma_m\sup_{d\in\mathbb D_n^s([d])}\bigl|\widehat{\mathfrak S}_{L,j-1}(d)\bigr|\Bigg\}.
\end{equation*}
There exists a deterministic sequence $\delta_{G,L,n}\to0$ such that $\mathcal E_{G,L,n}:=\{|\mathcal I_{m,L}(k_n)|\ge\pi_m k_n\}$ satisfies $\P(\mathcal E_{G,L,n})\ge1-\delta_{G,L,n}$.

\end{assumption}

The reference sets $S_r^*$ and $S_m^*$ may exhibit distinct but overlapping coordinate structures, reflecting the different roles of covariates in treatment assignment and outcome prediction discussed in Section~\ref{subsec:motivation_augmented_ratio}. The joint envelope accommodates both shared and target-specific coordinate structures, together with the coordinates selected along the greedy path.

For each loss, let $\xi_L^*(O)$ denote the centered target residual score: $\xi_L^*(O) = Y-m^*(\Z)$ under squared loss, whereas under the quantile check loss at level $\tau$, $\xi_L^*(O) = \psi_\tau \{Y-m_\tau^*(\Z)\}$ with $\psi_\tau(u) := \tau-\boldsymbol 1(u<0)$. 
For the empirical outcome analysis, define the complexity scale
\begin{equation}
\mathfrak C_{m,n}:=k_nJ_n\ell\log(e k_nJ_n\ell)\log(en)+\log\binom d\ell.
\label{eq:outcome_score_complexity}
\end{equation}

\begin{assumption}[Conditional outcome-score regularity]
\label{ass:outcome_process_regularity}
The observations $O_i=(Y_i,\Z_i)$ are independent and identically distributed, and $\mathfrak C_{m,n}=o(n)$. For the outcome loss under consideration, the target score satisfies $\E\{\xi_L^*(O)\mid\Z\}=0$ and $\E[\exp\{t\xi_L^*(O)\}\mid\Z]\le\exp(\sigma_L^2t^2/2)$ almost surely for every $t\in\mathbb R$, where $1\le\sigma_L<\infty$ is uniform in $n$.
\end{assumption}

\begin{prop}[Empirical oracle inequality and convergence rate under squared loss]
\label{prop:outcome_empirical_rate}
Suppose that Assumptions~\ref{ass:outcome_path_regularity} and \ref{ass:outcome_process_regularity} hold for $L(u)=u^2/2$. Then, for every $x\ge1$, with probability at least $1-\delta_{S,m,n}-\delta_{G,L,n}-Ce^{-x}$,
\begin{equation}
\begin{aligned}
\|m_{k_n}-m^*\|_n^2
\le C\Bigg[&
\inf_{h\in A_1\{\mathrm{Dic}_n^s(S_m^*)\}}
\Big\{\|h-m^*\|_n^2\\
&+\|h\|_{A_1\{\mathrm{Dic}_n^s(S_m^*)\}}^2
k_n^{-\rho_\ell}\{\log(ek_n)\}^{\rho_\ell}\Big\}
+\frac{\mathfrak C_{m,n}+x}{n}\Bigg].
\end{aligned}
\label{eq:main_outcome_empirical_oracle}
\end{equation}
If, in addition, $m^*\in\mathcal M_s(S_m^*)$ admits a representation $m^*(\z)=\sum_{j\ge1}f_{m,j}(\a_j^\top\z)$ satisfying $\sum_{j\ge1}\{\|f_{m,j}\|_\infty+\mathrm{TV}\{f_{m,j}^{(s)}\}\}\le C_m$ for some fixed constant $C_m<\infty$, then
\begin{equation}
\|m_{k_n}-m^*\|_n^2
=O_p\left\{k_n^{-\rho_\ell}\{\log(ek_n)\}^{\rho_\ell}
+\frac{\mathfrak C_{m,n}}n\right\}.
\label{eq:main_outcome_empirical_rate}
\end{equation}
\end{prop}

Accordingly, define $\delta_{m,n}^2:=k_n^{-\rho_\ell}\{\log(ek_n)\}^{\rho_\ell}+\mathfrak C_{m,n}/n$. When both $r^*$ and $m^*$ satisfy the additive ridge representation and summability conditions with a common envelope size $\ell$, the tuning choices in Corollary~\ref{cor:convergence_rate_of_rhat} yield squared-error bounds for both estimators with the same polynomial exponent $\alpha_r=\rho_\ell/(1+\rho_\ell)$ under the corresponding regularity conditions.

\begin{remark}[Quantile outcome loss]
\label{rem:quantile_outcome_rate}
The Supplement extends the empirical oracle inequality to the quantile check loss and establishes an analogous convergence rate under additional curvature and remainder conditions. More general convergence guarantees, including those for projected H\"older outcome functions, are also established in the Supplement.
\end{remark}

\subsection{Approximation of the Bias-Relevant Score}
\label{subsec:omega_approximation}

Recall from Section~\ref{subsec:motivation_augmented_ratio} that the bias-relevant score governing first-order sensitivity to density-ratio estimation error is, with $g^*(t):=g(t;\bt^*)$,
\[
\omega(\z)=\nabla_{\bt}g(t;\bt^*)\E[-\dot L\{Y-g^*(t)\}\mid\Z=\z].
\]
Our goal is to approximate $\omega$ by a uniformly bounded function $\omega_{V,n}$ in the learned space $V_n^{d_\theta}$, where $V_n:=\widehat{\mathcal V}_{k_n}$. Specifically, we seek to control $\|\omega-\omega_{V,n}\|_{2,n}$, where $\|v\|_{2,n}:=(\|v\|_2^2+\|v\|_n^2)^{1/2}$, with squared norms summed over coordinates for vector-valued functions.

This approximation is central to the subsequent inference analysis. Approximating $\omega$ within the learned space allows us to leverage the exact empirical balancing property of the  density-ratio refit to control nuisance-induced bias. We show below how outcome prediction, target-model approximation, and a score-transfer condition together yield the required two-norm approximation guarantee.

To connect the bias-relevant score with outcome learning, recall the conditional risk $\mathcal R(u;\z)$ defined above and write $S(u;\z):=\partial_u\mathcal R(u;\z)$ wherever this derivative exists.
 If the conditional risk is differentiable at its interior minimizer $m^*(\z)$, optimality gives $S\{m^*(\z);\z\}=0$. Provided also that differentiation agrees with the conditional residual score, it follows that
\[
\omega(\z)=\nabla_{\bt}g(t;\bt^*)
\bigl[S\{g^*(t);\z\}-S\{m^*(\z);\z\}\bigr].
\]
The following assumption specifies this regularity and permits an integral representation of the score difference. As before, $\dot L$ denotes differentiation with respect to the residual argument, interpreted as a measurable subgradient for nonsmooth losses.

\begin{assumption}[Conditional-risk regularity]
\label{ass:conditional_score_regularity}
For $Q$-almost every $\z$, let $\mathcal I(\z)$ denote the closed interval joining $m^*(\z)$ and $g^*(t)$. The conditional risk $u\mapsto\mathcal R(u;\z)$ is differentiable on an open neighborhood of $\mathcal I(\z)$, with derivative $S(u;\z):=\partial_u\mathcal R(u;\z)$. Moreover:
\begin{enumerate}
\item[(i)] \emph{Conditional score representation:} For every $u\in\mathcal I(\z)$, $S(u;\z) = -\E[\dot L(Y-u)\mid\Z=\z]$.
\item[(ii)] \emph{Absolute continuity:} The map $u\mapsto S(u;\z)$ is absolutely continuous on $\mathcal I(\z)$.
\end{enumerate}
\end{assumption}

Under Assumption~\ref{ass:conditional_score_regularity}, absolute continuity gives the average curvature, for distinct endpoints,
\[
A(\z):=\frac{S\{g^*(t);\z\}-S\{m^*(\z);\z\}}{g^*(t)-m^*(\z)}
=\int_0^1\dot S\bigl(m^*(\z)+v\{g^*(t)-m^*(\z)\};\z\bigr)\,dv.
\]
For squared loss, $A=1$; for quantile loss, $\dot S(u;\z)=f_{Y\mid Z}(u\mid\z)$ almost everywhere on the segment, so $A_\tau$ is its average conditional density. At coincident endpoints, use $A=1$ for squared loss and $A_\tau(\z)=f_{Y\mid Z}\{m_\tau^*(\z)\mid\z\}$ when the density is continuous there. The general measurable extension is specified in Supplement~\SuppOmegaTwoNormApproximationSubsection{}.

Define $H=(H_1,\ldots,H_{d_\theta})^\top$ by $H_j(\z):=\partial_{\theta_j}g(t;\bt^*)A(\z)$. Then
\begin{equation}
\omega(\z)=H(\z)\{g^*(t)-m^*(\z)\}.
\label{eq:main_omega_curvature_representation}
\end{equation}
This identity holds $Q$-almost surely. For a vector-valued function $v=(v_1,\ldots,v_{d_\theta})^\top$, define $\|v\|_{\infty,2}:=\sup_{\z\in\mathcal Z}\{\sum_{j=1}^{d_\theta}v_j(\z)^2\}^{1/2}$. For the score approximation result below, assume that $d_\theta$ is fixed and choose measurable versions of $H$ and $\omega$ preserving the identity on the design domain, with $\|H\|_{\infty,2}\le C_H$ and $\|\omega\|_{\infty,2}\le M_\omega$ for fixed constants.

For a measurable target-model approximant $g_{V,n}\in V_n$, let $c_n:=g_{V,n}-m_{k_n}\in V_n$. By \eqref{eq:main_omega_curvature_representation} and the boundedness of $H$, the error $\|\omega-Hc_n\|_n$ is controlled by the outcome prediction error of $m_{k_n}$ and the target-model approximation error of $g_{V,n}$. Thus, outcome prediction and target-model approximation jointly provide an approximation to the bias-relevant score $\omega$.

To translate shared coordinate structures into score approximation within the learned space, we need to account for the multiplication by $H$. Since multiplication by $H$ does not generally preserve the selected space, we seek an in-space approximation to $Hc_n$, with a uniform bound to support the subsequent empirical-to-population comparison and exploit exact empirical balancing.

For a deterministic $W_n>0$, let $\mathcal W_n(W_n):=\{w\in V_n^{d_\theta}:\|w\|_{\infty,2}\le W_n\}$ denote the uniformly bounded functions in the selected space. We measure the approximation error of $Hc_n$ within this class by
\begin{equation}
\eta_{H,n}(W_n):=\inf_{w\in\mathcal W_n(W_n)}\|Hc_n-w\|_n.
\label{eq:bounded_score_transfer_defect}
\end{equation}
The following assumption controls this approximation error together with the target-model approximation error for the same $g_{V,n}$.

\begin{assumption}[Bounded score transfer]
\label{ass:omega_transfer}
There are deterministic nonnegative sequences $a_{g,n}$ and $a_{H,n}$ such that:
\begin{enumerate}
\item[(i)] \emph{Target-model compatibility.} A measurable $g_{V,n}\in V_n$ satisfies $\|g_{V,n}-g^*\|_n=O_p(a_{g,n})$.
\item[(ii)] \emph{Score-transfer approximation.} For this same $g_{V,n}$ and the actual outcome refit, $\eta_{H,n}(W_n)=O_p(a_{H,n})$.
\end{enumerate}
\end{assumption}

\begin{prop}[Two-norm approximation of the bias-relevant score]
\label{prop:omega_approximation}
Suppose Assumption~\ref{ass:conditional_score_regularity}, the joint active-coordinate envelope in Assumption~\ref{ass:outcome_path_regularity}(i), and the bounded-score conditions above hold. Let $L_{\omega,n}:=1+W_n+M_\omega$ and $\lambda_n:=\sqrt{\mathfrak C_{m,n}/n}$.
If $\|m_{k_n}-m^*\|_n=O_p(\delta_{m,n})$ and Assumption~\ref{ass:omega_transfer} holds, define
\[
\delta_{\omega,n}:=\delta_{m,n}+a_{g,n}+a_{H,n}+L_{\omega,n}\lambda_n.
\]
Then there exists a measurable $\omega_{V,n}\in\mathcal W_n(W_n)$ such that
\begin{equation}
\|\omega-\omega_{V,n}\|_{2,n}=O_p(\delta_{\omega,n}).
\label{eq:omega_two_norm_approximation_body}
\end{equation}
\end{prop}

The outcome prediction rate is supplied by Proposition~\ref{prop:outcome_empirical_rate} for squared loss and by the conditional quantile extension in Remark~\ref{rem:quantile_outcome_rate}. In particular, $\delta_{\omega,n}\to0$ ensures consistent two-norm score approximation. If $a_{g,n}+a_{H,n}+L_{\omega,n}\lambda_n=O(\delta_{m,n})$, the score approximation achieves the outcome prediction rate. Such rate matching is not required for inference; the relevant product-rate condition is discussed in Remark~\ref{rem:score_transfer_sensitivity}.

\begin{remark}[Score transfer under classical statistical models]
\label{rem:multiplier_approximation_stability}
Under standard smoothness conditions and suitable low-dimensional representations in the learned space, score transfer can be established for a variety of classical statistical models. For mean-based targets, the bias-relevant score depends on the covariates through the conditional mean, giving rise to shared representation structures in interactive and partially linear regression models \cite{chernozhukov2018double,robinson1988root} and additive ridge models \cite{friedmanProjectionPursuitRegression1981}. For quantile-based targets, the conditional quantile and the bias-relevant score can share low-dimensional structures in classical location-shift and structured location-scale models \cite{koenker1978quantiles,koenker1982heteroscedasticity}, distributional index models \cite{henzi2023distributional}, and transformation models \cite{cheng1995transformation}. See Supplement~\SuppSufficientMultiplierStabilitySubsection{} for details.
\end{remark}

\section{Semiparametric Inference for Causal Estimation}
\label{sec:semiparametric_inference}
We now turn to statistical inference for causal parameters estimated using APPDRE. Building on the density-ratio and outcome approximation results developed in the preceding sections, we establish asymptotic normality of the resulting causal estimator without sample splitting. The key mechanism combines exact empirical balancing over the learned projection space with approximation of the bias-relevant score, allowing the effect of density-ratio estimation on the downstream causal estimator to be controlled. We further develop a warm-started multiplier bootstrap for constructing asymptotically valid confidence intervals.

We consider pointwise asymptotic inference under a fixed observed-data distribution $P_O$, with fixed, potentially large ambient dimension $d$ and fixed target dimension $d_\theta$. We retain the design-domain and activation conventions of Section~\ref{sec:theory_density_ratio}, while the nuisance complexities $k_n$ and $J_n$ may increase with $n$ under the stated tuning conditions.

We impose the following causal identification condition.

\begin{assumption}[Consistency and unconfoundedness]
\label{ass:unconfoundedness}
The observed outcome satisfies $Y=Y^*(T)$ almost surely, and, for every $t\in\mathcal T$, $Y^*(t)\perp T\mid\X$.
\end{assumption}

Under Assumption~\ref{ass:unconfoundedness} and the overlap condition imposed below, the causal functional in \eqref{eq:loss_with_stabilized_weighting} is identified from the observed-data distribution.
Using the APPDRE estimator $\widehat r_{k_n}$, we estimate the causal parameter $\bt^*$ by
\begin{equation*}
\widehat{\bt} \in \arg\min_{\bt\in\Theta} \mathbb P_n \bigl[ \widehat r_{k_n}(\Z) L\{Y-g(T;\bt)\} \bigr].
\end{equation*}

\subsection{Asymptotic Normality}

Although $\widehat{\bt}$ is defined through weighted M-estimation, the APPDRE weights are learned from the same observations using a data-adaptively selected projection space. Establishing asymptotic normality therefore requires controlling the effect of density-ratio estimation in addition to the usual local M-estimation expansion. We first introduce the relevant regularity and nuisance approximation conditions before presenting the asymptotic distribution.

Let $\Psi(\bt):=\E[r^*(\Z)\psi(O;\bt)]$, where $\psi$ is defined in \eqref{eq:causal_estimating_score}, and let $U:=\left.\partial_{\bt^\top}\Psi(\bt)\right|_{\bt=\bt^*}$.

\begin{assumption}[Parameter identification and local M-estimation regularity]
\label{assump:causal_local_regularity}
The following conditions hold for some $\delta>0$.
\begin{enumerate}
\item[(i)] \emph{Identification and continuity.} The parameter space $\Theta\subset\mathbb R^{d_\theta}$ is compact, and $\bt^*$ is the unique interior minimizer of $M(\bt):=\E[r^*(\Z)L\{Y-g(T;\bt)\}]$. The map $(t,\bt)\mapsto g(t;\bt)$ is jointly measurable, and $g(t;\cdot)$ is continuous on $\Theta$ for $P_T$-almost every $t$. The loss $L$ is finite and continuous.

\item[(ii)] \emph{Target-model smoothness.} There exists a neighborhood $\mathcal N$ of $\bt^*$ such that $g(t;\bt)$ is twice continuously differentiable in $\bt$, with uniformly bounded first and second derivatives over $t$ and $\bt\in\mathcal N$.

\item[(iii)] \emph{Score regularity and curvature.} The population score map $\Psi$ is Fr\'echet differentiable at $\bt^*$, with nonsingular derivative $U$. For smooth losses, $L$ is continuously differentiable, and there exists a measurable envelope $G_\psi$ with $\E(G_\psi^{2+\delta})<\infty$ such that
\[
\|\psi(O;\bt)-\psi(O;\gamma)\|\le G_\psi(O)\|\bt-\gamma\|,\qquad \bt,\gamma\in\mathcal N,
\]
almost surely. For the quantile check loss, the conditional density $f_{Y\mid\Z}(y\mid\z)$ is bounded and uniformly continuous in $y$, uniformly over $\z$, on a fixed-width neighborhood of $\{g(t;\bt):\bt\in\mathcal N\}$, and $U$ is positive definite.

\item[(iv)] \emph{Moment and score-envelope regularity.} The bias-relevant score satisfies $\|\omega\|_{\infty,2}<\infty$, and
\[
\E\bigl[\sup_{\bt\in\Theta}|L\{Y-g(T;\bt)\}|^{2+\delta}\bigr]
+\E\bigl[\sup_{\bt\in\mathcal N}\|\psi(O;\bt)\|^{2+\delta}\bigr]<\infty.
\]
\end{enumerate}
\end{assumption}

Conditions (i)--(iii) provide the identification and local regularity needed for M-estimation, including the conditional-density requirement for the nonsmooth quantile loss. Condition (iv) supplies the moment and boundedness controls used in the empirical-process and truncation arguments.

Under Assumption~\ref{assump:causal_local_regularity}, the population first-order condition yields $\Psi(\bt^*)=0$, and hence $\E[r^*(\Z)\omega(\Z)]=0$. Explicit expressions for $U$ under squared and quantile losses, including nonlinear target models, are provided in Supplement~\SuppLocalWeightedMEstimationSubsection{}.

The inference analysis further requires accurate density-ratio estimation and sufficient approximation of the bias-relevant score within the learned space. We state these nuisance conditions in an indexed form that applies to both the original estimator and its multiplier-bootstrap refinement.

For $b=0$, set $w_i^{(0)}=1$, $\widehat{\mathcal V}_{k_n}^{(0)}=\widehat{\mathcal V}_{k_n}$, $r_{k_n}^{(0)}=r_{k_n}$, $\widehat r_{k_n}^{(0)}=\widehat r_{k_n}$ and $\|\cdot\|_{n,0}=\|\cdot\|_n$. For $b\ge1$, the superscript $(b)$ refers to a generic multiplier replicate defined in Section~\ref{subsec:multiplier_bootstrap}. Let $P_0$ denote the original sampling law and $P_b$, for $b\ge1$, the conditional multiplier law given the data. Accordingly, $O_{P_0}=O_p$ and $O_{P_b}=O_{P^*}$, with conditional statements interpreted in probability under the original sampling law; the corresponding $o$-notation is analogous. Each condition is imposed for a fixed $b$, not uniformly over all replicates.

\begin{assumption}[Indexed nuisance approximation, $(\mathrm{NA}_b)$]
\label{assump:causal_nuisance_rates}
Fix an index $b\ge0$. Use deterministic rates $\delta_{r,n},\delta_{\omega,n}\to0$ and the same deterministic envelope $W_n>0$ for each index invoked by a theorem. The condition $(\mathrm{NA}_b)$ consists of the following.
\begin{enumerate}
\item[(i)] \emph{Overlap and truncation.} The stabilized density ratio satisfies $0<m_r\le r^*(\z)\le M_r<\infty$. The truncation level satisfies $t_n\to\infty$ and $t_n>M_r$ eventually.
\item[(ii)] \emph{Representation and ratio approximation.} With $P_b$-probability tending to one, $\widehat{\mathcal V}_{k_n}^{(b)}$ belongs to the admissible deterministic sparse-union class $\mathfrak V_{k_n,J_n}^{(\ell)}$ defined in Supplement~\SuppProductMultiplierProcessControlSubsection{}, and the global untruncated ratio refit is finite and well posed. The refits satisfy
\[
\begin{aligned}
\|\widehat r_{k_n}^{(b)}-r^*\|_2+\|\widehat r_{k_n}^{(b)}-r^*\|_{n,b}&=O_{P_b}(\delta_{r,n}),\quad 
\|r_{k_n}^{(b)}-r^*\|_{n,b}=O_{P_b}(\delta_{r,n}).
\end{aligned}
\]
\item[(iii)] \emph{Bounded score approximation.} There is a measurable $\omega_{V,n}^{(b)}\in\{\widehat{\mathcal V}_{k_n}^{(b)}\}^{d_\theta}$ such that
\[
\begin{aligned}
\|\omega-\omega_{V,n}^{(b)}\|_2+\|\omega-\omega_{V,n}^{(b)}\|_{n,b}
&=O_{P_b}(\delta_{\omega,n}),\quad 
\|\omega_{V,n}^{(b)}\|_{\infty,2}\le W_n.
\end{aligned}
\]
The uniform bound is taken over the common design support.
\end{enumerate}
\end{assumption}

For original-sample normality, only $(\mathrm{NA}_0)$ is required. The density-ratio bounds required for inference are established in Corollary~\SuppCausalProductRatioRateCorollary{} under the product-marginal conditions of Corollary~\SuppRatioProductMarginalRateCorollary{}. The bounded score approximation rate is provided by Proposition~\ref{prop:omega_approximation}, which connects outcome prediction and score-transfer approximation to the downstream inference requirements.

To control the remaining conditionally centered score fluctuations, we impose the following regularity condition.

\begin{assumption}[Original-sample conditional score regularity]
\label{assump:causal_process_control}
Let $\zeta(O):=\psi(O;\bt^*)-\omega(\Z)$. There exists a constant $\sigma_\zeta\ge1$, independent of $n$, such that
\[
\E[\exp\{t\zeta_j(O)\}\mid\Z]\le\exp(\sigma_\zeta^2t^2/2),
\qquad t\in\mathbb R,\quad j=1,\ldots,d_\theta.
\]
\end{assumption}

For squared loss, this condition follows from the conditional sub-Gaussian residual assumption in Assumption~\ref{ass:outcome_process_regularity} and the bounded target gradient. For quantile loss, it follows from the boundedness of the quantile score and target gradient.

The nuisance-induced remainder involves terms of orders $\delta_{r,n}^2$ and $\delta_{r,n}\delta_{\omega,n}$. We impose the following conditions to ensure that these terms are negligible at the root-$n$ scale.

\begin{assumption}[Nuisance rate conditions]
\label{assump:causal_first_order_rates}
Let $t_n\asymp\log(en)$ and use deterministic nuisance-rate scales satisfying $\log(en)\lambda_n=O(\delta_{r,n})$ and $L_{\omega,n}\lambda_n=O(\delta_{\omega,n})$. Assume
\[
\sqrt n\,\delta_{r,n}^2\to0,\qquad
\sqrt n\,\delta_{r,n}\delta_{\omega,n}\to0.
\]
\end{assumption}

Under the additive ridge representation and summability conditions of Corollary~\ref{cor:convergence_rate_of_rhat} and Proposition~\ref{prop:outcome_empirical_rate}, the common tuning $k_n\asymp n^{1/(1+\rho_\ell)}$ and $J_n\asymp1$ yields ratio and outcome squared-error bounds with polynomial exponent $\alpha_r=\rho_\ell/(1+\rho_\ell)>1/2$. If $a_{g,n}+a_{H,n}+L_{\omega,n}\lambda_n=O(\delta_{m,n})$, then $\delta_{\omega,n}=O(\delta_{m,n})$, and both nuisance-rate conditions hold under the corresponding regularity conditions, including those of Remark~\ref{rem:quantile_outcome_rate} for quantile loss. More general joint tuning regimes are discussed in Supplement~\SuppOriginalInferenceRateVerificationSubsubsection{}.

\begin{theorem}[Asymptotic linearity and normality]
\label{thm:normality}
Suppose Assumptions~\ref{ass:unconfoundedness}, \ref{assump:causal_local_regularity}, \ref{assump:causal_process_control} and \ref{assump:causal_first_order_rates} hold, together with $(\mathrm{NA}_0)$ of Assumption~\ref{assump:causal_nuisance_rates}. Then $\widehat\bt \overset p\longrightarrow \bt^*$, and
\begin{equation*}
\widehat\bt-\bt^* = -U^{-1} \frac1n \sum_{i=1}^n \xi(O_i;\bt^*) + o_p(n^{-1/2}),
\end{equation*}
where $\xi(O;\bt^*)$ is given by
\begin{equation}
\begin{aligned}
\xi(O;\bt^*) :={}& r^*(T,\X) \{\psi(O;\bt^*)-\omega(T,\X)\} \\
&+ \E[ r^*(T,\X)\omega(T,\X) \mid T ] + \E[ r^*(T,\X)\omega(T,\X) \mid\X ].
\end{aligned}
\label{eq:normality_influence_function}
\end{equation}
Moreover,
$\sqrt n (\widehat\bt-\bt^*) \overset d\longrightarrow N(0,V)$, where $V = U^{-1}\Sigma U^{-\top}$
and $\Sigma := \E[ \xi(O;\bt^*) \xi(O;\bt^*)^\top ]$.
\end{theorem}

The influence function $-U^{-1}\xi(O;\bt^*)$ coincides with the efficient influence function derived by \cite{aiUnifiedFrameworkEfficient2021} for the corresponding causal parameter and semiparametric model. Consequently, the asymptotic variance $V$ equals the associated semiparametric efficiency bound.

\begin{remark}[Sensitivity to imperfect score transfer]
\label{rem:score_transfer_sensitivity}
The score approximation rate need not match the outcome prediction rate. Recall that $\delta_{\omega,n}=\delta_{m,n}+a_{g,n}+a_{H,n}+L_{\omega,n}\lambda_n$. Since the nuisance remainder is $O_p(\delta_{r,n}^2+\delta_{r,n}\delta_{\omega,n})$, the contribution of score-transfer error is at most $O_p(\delta_{r,n}a_{H,n})$. Consequently, this contribution is negligible at the root-$n$ scale whenever $\sqrt n\,\delta_{r,n}a_{H,n}\to0$. Under the preceding additive ridge tuning, this condition holds if $a_{H,n}=O(n^{-\beta_H})$ for some $\beta_H>1/\{2(1+\rho_\ell)\}$, allowing slower polynomial convergence than the outcome prediction rate. Thus, slower score-transfer approximation can be accommodated by sufficiently accurate density-ratio estimation, provided the other conditions for asymptotic normality are satisfied.
\end{remark}

\subsection{Confidence Intervals via Warm-Started Multiplier Bootstrap}
\label{subsec:multiplier_bootstrap}

To approximate the sampling distribution of $\widehat\bt$, we develop a multiplier bootstrap that accounts for both APPDRE learning and subsequent causal estimation. Each bootstrap replicate uses a common set of observation weights to refine the learned representation, refit the density ratio, and recompute the causal estimator. The representation refinement is warm-started from the original APPDRE fit, with the projection depth $k_n$ held fixed.

For each bootstrap replicate $b$, draw $e_i^{(b)}\overset{\mathrm{i.i.d.}}\sim\operatorname{Exp}(1)$, independently of the observed data, and define $\bar e^{(b)}:=n^{-1}\sum_{i=1}^n e_i^{(b)}$ and $w_i^{(b)}:=e_i^{(b)}/\bar e^{(b)}$. Let $\P^*$ and $\E^*$ denote probability and expectation under the multiplier law conditional on the observed data.

For measurable functions $h(O)$ and $f(\Z)$, define the weighted empirical operators $\mathbb P_n^{(b)}h:=n^{-1}\sum_{i=1}^n w_i^{(b)}h(O_i)$ and $Q_n^{(b)}f:=n^{-1}\sum_{i=1}^n w_i^{(b)}f(\Z_i)$. Let $P_{n,T}^{(b)}$ and $P_{n,X}^{(b)}$ denote the corresponding weighted empirical marginal measures. Their product is
\begin{equation*}
P_{n,\otimes}^{(b)}f := \bigl(P_{n,T}^{(b)}\otimes P_{n,X}^{(b)}\bigr)f = \frac1{n^2}\sum_{i=1}^n\sum_{j=1}^n w_i^{(b)}w_j^{(b)}f(T_i,\X_j).
\end{equation*}
For functions of $\Z$, write $\|f\|_{n,b}^2:=Q_n^{(b)}(f^2)$.

Starting from the original APPDRE fit, each bootstrap replicate applies the same orthogonal-greedy algorithm with multiplier-weighted empirical criteria, keeping the projection depth $k_n$ fixed at its originally selected value. Let $\widehat{\mathcal V}_{k_n}^{(b)}$ denote the resulting learned space.

The density-ratio coefficients are globally refitted over the final space:
\begin{equation*}
r_{k_n}^{(b)} \in \arg\min_{r\in\widehat{\mathcal V}_{k_n}^{(b)}} \left\{ \frac12 Q_n^{(b)}(r^2) - P_{n,\otimes}^{(b)}r \right\}.
\end{equation*}
Whenever this weighted refit is well posed, it satisfies the exact weighted balancing identity
$Q_n^{(b)} \bigl\{ r_{k_n}^{(b)}v \bigr\} = P_{n,\otimes}^{(b)}v,\,\forall v\in\widehat{\mathcal V}_{k_n}^{(b)}$. 

Let $\widehat r_{k_n}^{(b)} := T_{t_n}\{r_{k_n}^{(b)}\}$. The corresponding bootstrap causal estimator is
\begin{equation*}
\widehat\bt^{(b)} \in \arg\min_{\bt\in\Theta} \mathbb P_n^{(b)} \left[ \widehat r_{k_n}^{(b)}(\Z) L\{Y-g(T;\bt)\} \right].
\end{equation*}

\begin{theorem}[Multiplier-bootstrap validity]
\label{thm:bootstrap}
Suppose the conditions of Theorem~\ref{thm:normality} hold. For a generic exponential-multiplier replicate $b\ge1$, suppose additionally that $(\mathrm{NA}_b)$ of Assumption~\ref{assump:causal_nuisance_rates} holds with the same deterministic rates and envelope as $(\mathrm{NA}_0)$. Then, conditionally on the observed data and in probability under the original sampling law,
\begin{equation*}
\sqrt n \bigl( \widehat\bt^{(b)}-\widehat\bt \bigr) = -U^{-1} \frac1{\sqrt n} \sum_{i=1}^n \{w_i^{(b)}-1\} \xi(O_i;\bt^*) + o_{P^*}(1).
\end{equation*}
Moreover, $\sqrt n \bigl( \widehat\bt^{(b)}-\widehat\bt \bigr) \rightsquigarrow_P N(0,V)$, where $V$ is defined in Theorem~\ref{thm:normality}. Hence the conditional multiplier distribution consistently estimates the limiting distribution of $\sqrt n(\widehat\bt-\bt^*)$.
\end{theorem}

For coordinatewise inference, let $q_{j,\gamma}^*$ denote the conditional $\gamma$-quantile of $\widehat\theta_j^{(b)}$. For any $j$ with $V_{jj}>0$, the percentile interval $\mathrm{CI}_{j,1-\alpha}=[q_{j,\alpha/2}^*,q_{j,1-\alpha/2}^*]$ has asymptotic coverage $1-\alpha$.

\section{Proofs of the Main Theoretical Results}
\label{sec:body_proofs}

We present the main arguments for the theoretical results of the proposed additive projection-pursuit framework: density-ratio risk bounds, bias-relevant score approximation, and semiparametric inference for causal estimation. Technical lemmas and proofs of the remaining results are provided in Supplement~\SuppProofsDensityRatioSection{}--\SuppProofsCausalInferenceSection{}.

\subsection{Non-asymptotic Density-Ratio Bound}
\label{subsec:main_proof_ratio}

\begin{proof}[Proof of Theorem~\ref{thm:nonasymptotic_convergence_rate}]
Write $\widehat r=\widehat r_{k_n}$ and $r=r_{k_n}$ for brevity. Fix an arbitrary deterministic comparator $h\in A_1\{\mathrm{Dic}_n^s(S_r^*)\}$ and define $\Delta_{r,n}(h):=[\widehat{\mathcal L}_{r,n}(h)-\widehat{\mathcal L}_{r,n}(r^*)]_+$. We decompose the population risk as
\[
\E\|\widehat r-r^*\|_Q^2
\le 2\E\|\widehat r-r^*\|_{n_q}^2+\E\mathcal G_n,
\qquad
\mathcal G_n:=[\|\widehat r-r^*\|_Q^2-2\|\widehat r-r^*\|_{n_q}^2]_+.
\]

\emph{Empirical estimation error.}
The quadratic structure of the empirical density-ratio loss gives
\[
\begin{aligned}
\tfrac12\|\widehat r-r^*\|_{n_q}^2
={}&\{\widehat{\mathcal L}_{r,n}(h)-\widehat{\mathcal L}_{r,n}(r^*)\}
+\{\widehat{\mathcal L}_{r,n}(r)-\widehat{\mathcal L}_{r,n}(h)\}\\
&+\{P_{n_p}(\widehat r-r^*)-Q_{n_q}[r^*(\widehat r-r^*)]\}+\{\widehat{\mathcal L}_{r,n}(\widehat r)-\widehat{\mathcal L}_{r,n}(r)\}.
\end{aligned}
\]
The four terms correspond to comparator approximation, greedy approximation, sampling fluctuations, and clipping effects, respectively.

For $v=h-r^*$, the first term equals $\tfrac12Q_{n_q}(v^2)-\{P_{n_p}v-Q_{n_q}(r^*v)\}$. By the density-ratio identity, independence of the two samples, and boundedness of $r^*$,
\[
\E|P_{n_p}v-Q_{n_q}(r^*v)|^2
\le \frac{M_r+M_r^2}{n}\|v\|_Q^2.
\]
Consequently, Cauchy--Schwarz and Young's inequalities give $\E\Delta_{r,n}(h)\le C\{\|h-r^*\|_Q^2+n^{-1}\}$.

By Corollary~\SuppAdaptiveRatioGreedyBoundCorollary{}, on $\mathcal E_{S,n}\cap\mathcal E_{G,n}$,
\[
\widehat{\mathcal L}_{r,n}(r)-\widehat{\mathcal L}_{r,n}(h)
\le C\|h\|_{A_1\{\mathrm{Dic}_n^s(S_r^*)\}}^2
k_n^{-\rho_\ell}\{\log(ek_n)\}^{\rho_\ell}.
\]
For the sampling fluctuation, Lemma~\SuppRatioClippedOffsetLemma{} with $\vartheta=1/16$ and $x=\log(en)$ gives, on an additional high-probability event,
\[
|P_{n_p}(\widehat r-r^*)-Q_{n_q}\{r^*(\widehat r-r^*)\}|
\le\tfrac1{16}\|\widehat r-r^*\|_{n_q}^2+C\frac{t_n\mathfrak D_n}{n}.
\]
The uniformity of this bound accommodates the adaptive selection of $\widehat r$. Moreover, Lemma~\SuppRatioClippingLossIdentityLemma{} gives
\[
\widehat{\mathcal L}_{r,n}(\widehat r)-\widehat{\mathcal L}_{r,n}(r)
\le\Gamma_{n,+}-\tfrac12\|r-\widehat r\|_{n_q}^2.
\]

Let $\mathcal E_n$ denote the intersection of the coordinate-envelope, weak-greedy, and empirical-process events, so that $\P(\mathcal E_n^c)\le\delta_{S,n}+\delta_{G,n}+C/n$. Combining the preceding bounds and absorbing the quadratic fluctuation term yields, on $\mathcal E_n$,
\begin{equation}
\|\widehat r-r^*\|_{n_q}^2
\le A_n(h)+C_0\Delta_{r,n}(h)+C_0\Gamma_{n,+},
\label{eq:main_ratio_empirical_good_event}
\end{equation}
where $C_0\ge1$ is fixed and
\[
A_n(h):=C\left\{\|h\|_{A_1\{\mathrm{Dic}_n^s(S_r^*)\}}^2
k_n^{-\rho_\ell}\{\log(ek_n)\}^{\rho_\ell}
+\frac{t_n\mathfrak D_n}{n}\right\}.
\]

Since $0\le\widehat r,r^*\le t_n$, the empirical squared error is bounded by $t_n^2$ for every realization. Combining this deterministic bound with \eqref{eq:main_ratio_empirical_good_event} caps the clipping contribution at $C_0(\Gamma_{n,+}\wedge t_n^2)$ on $\mathcal E_n$. Taking expectations and using the comparator loss bound gives
\begin{equation}
\begin{aligned}
\E\|\widehat r-r^*\|_{n_q}^2
\le{}& C\|h-r^*\|_Q^2+A_n(h)+C_0\E[\Gamma_{n,+}\wedge t_n^2]\\
&+Ct_n^2(\delta_{S,n}+\delta_{G,n}+n^{-1}).
\end{aligned}
\label{eq:main_ratio_empirical_component}
\end{equation}

\emph{Empirical-to-population discrepancy.}
By Corollary~\SuppOracleEnvelopeGeneralizationCorollary{} and Assumption~\ref{ass:active_coordinate_envelope},
\begin{equation}
\E\mathcal G_n
\le C\frac{t_n^2\mathfrak D_n}{n}+Ct_n^2\delta_{S,n}.
\label{eq:main_ratio_generalization_component}
\end{equation}

Since $t_n\ge1$, the statistical term in $A_n(h)$ and the failure contribution $t_n^2/n$ are absorbed into $Ct_n^2\mathfrak D_n/n$. Combining the empirical and population-transfer bounds, and taking the infimum over all deterministic comparators $h\in A_1\{\mathrm{Dic}_n^s(S_r^*)\}$, proves \eqref{eq:ratio_clipping_population_risk}.
\end{proof}

\subsection{Transfer to the Bias-Relevant Score}
\label{subsec:main_proof_omega}

\begin{proof}[Proof of Proposition~\ref{prop:omega_approximation}]
We first construct an approximation to $\omega$ within the learned space under the empirical norm, and then transfer the resulting bound to the population norm.

\emph{Empirical approximation.}
Recall that $c_n=g_{V,n}-m_{k_n}\in V_n$. For any $w\in\mathcal W_n(W_n)$, the triangle inequality gives
\[
\|\omega-w\|_n
\le \|\omega-Hc_n\|_n+\|Hc_n-w\|_n.
\]
By the curvature representation \eqref{eq:main_omega_curvature_representation} and the boundedness of $H$, the first term satisfies
\[
\|\omega-Hc_n\|_n
\le C_H\left\{\|m_{k_n}-m^*\|_n+\|g_{V,n}-g^*\|_n\right\}.
\]
For the second term, the bounded score-transfer defect $\eta_{H,n}(W_n)$ characterizes the best empirical approximation to $Hc_n$ within $\mathcal W_n(W_n)$. Applying Lemma~\SuppBoundedScoreSelectionLemma{} with tolerance $\varepsilon=\lambda_n^2$, we obtain a measurable $\omega_{V,n}\in\mathcal W_n(W_n)$ such that
\[
\|\omega-\omega_{V,n}\|_n
\le C_H\left\{\|m_{k_n}-m^*\|_n+\|g_{V,n}-g^*\|_n\right\}
+\eta_{H,n}(W_n)+\lambda_n.
\]
By the assumed outcome prediction rate and Assumption~\ref{ass:omega_transfer}, it follows that
\[
\|\omega-\omega_{V,n}\|_n
=O_p(\delta_{m,n}+a_{g,n}+a_{H,n}+\lambda_n).
\]

\emph{Empirical-to-population transfer.}
To control the two-norm error, recall that
\[
\|\omega-\omega_{V,n}\|_{2,n}^2
=\|\omega-\omega_{V,n}\|_n^2+\|\omega-\omega_{V,n}\|_2^2.
\]
By Lemma~\SuppBoundedScoreBridgeLemma{} and the joint active-coordinate envelope, for every $x\ge1$, with probability at least $1-\delta_{S,m,n}-Ce^{-x}$,
\[
\|\omega-\omega_{V,n}\|_{2,n}^2
\le 3\|\omega-\omega_{V,n}\|_n^2
+CL_{\omega,n}^2\frac{\mathfrak C_{m,n}+x}{n}.
\]
The bound holds uniformly over the relevant deterministic function class and therefore applies to the data-adaptively selected $\omega_{V,n}$. Since $\delta_{S,m,n}\to0$, $L_{\omega,n}\ge1$, and $\lambda_n=\sqrt{\mathfrak C_{m,n}/n}$, combining this bound with the empirical approximation rate gives
\[
\|\omega-\omega_{V,n}\|_{2,n}
=O_p\left(\delta_{m,n}+a_{g,n}+a_{H,n}
+L_{\omega,n}\lambda_n\right)
=O_p(\delta_{\omega,n}),
\]
which proves \eqref{eq:omega_two_norm_approximation_body}.
\end{proof}

\subsection{Asymptotic Linearity and Multiplier Bootstrap}
\label{subsec:main_proof_inference}

Theorems~\ref{thm:normality} and~\ref{thm:bootstrap} follow from a unified weighted expansion. Exact balance converts the learned-space contribution of the density-ratio error into a product-marginal empirical term, while the remaining remainders are controlled by the nuisance and process rates. A product-marginal H\'ajek expansion and local M-estimation then yield asymptotic normality and multiplier-bootstrap validity.

\begin{proof}[Proof of Theorems~\ref{thm:normality} and~\ref{thm:bootstrap}]
We use the indexed notation preceding Assumption~\ref{assump:causal_nuisance_rates}, with $\widehat\bt^{(0)}:=\widehat\bt$, $\mathbb P_n^{(0)}=\mathbb P_n$, $Q_n^{(0)}=Q_n$, and $P_{n,\otimes}^{(0)}=P_{n,\otimes}$. We work under $(\mathrm{NA}_0)$ for the original sample and additionally under $(\mathrm{NA}_b)$ for $b\ge1$ when establishing bootstrap validity.

\emph{Removal of nuisance-estimation effects.}
Write $\psi^*(O) := \psi(O;\bt^*)$ and $\omega(\Z) := \E\{\psi^*(O)\mid\Z\}$, and define the weighted empirical score $\widehat\Psi_n^{(b)}(\bt) := \mathbb P_n^{(b)} [ \widehat r_{k_n}^{(b)}(\Z) \psi(O;\bt) ]$. Let $\Delta_{\omega,n}^{(b)} := \omega-\omega_{V,n}^{(b)}$. We first split $\widehat r_{k_n}^{(b)}\psi^* = \widehat r_{k_n}^{(b)}(\psi^*-\omega) + \widehat r_{k_n}^{(b)}\omega$. Since $\omega$ and all density-ratio terms depend only on $\Z$, the operator $\mathbb P_n^{(b)}$ reduces to $Q_n^{(b)}$ on the second term. Moreover, exact weighted balance gives, componentwise, $Q_n^{(b)} \{ r_{k_n}^{(b)} \omega_{V,n}^{(b)} \} = P_{n,\otimes}^{(b)} \omega_{V,n}^{(b)}$. Adding and subtracting $r^*$ and $\omega_{V,n}^{(b)}$ therefore yields
\begin{equation*}
\widehat\Psi_n^{(b)}(\bt^*) = \mathbb P_n^{(b)} \{r^*(\psi^*-\omega)\} + P_{n,\otimes}^{(b)}\omega + R_{1n}^{(b)} + B_{0n}^{(b)} + R_{2n}^{(b)} + R_{3n}^{(b)},
\end{equation*}
where the remainder terms are defined as
\begin{align*}
&R_{1n}^{(b)} := \mathbb P_n^{(b)}\bigl[ \{\widehat r_{k_n}^{(b)}-r^*\}(\psi^*-\omega)\bigr], 
\quad B_{0n}^{(b)} := Q_n^{(b)}\bigl[ \{\widehat r_{k_n}^{(b)}-r_{k_n}^{(b)}\}\omega_{V,n}^{(b)}\bigr], \\
&R_{2n}^{(b)} := Q_n^{(b)}\bigl[ \{\widehat r_{k_n}^{(b)}-r^*\}\Delta_{\omega,n}^{(b)}\bigr], 
\qquad\,\,\,\, R_{3n}^{(b)} := Q_n^{(b)}\bigl[ r^*\Delta_{\omega,n}^{(b)}\bigr] - P_{n,\otimes}^{(b)}\Delta_{\omega,n}^{(b)}.
\end{align*}

We first control the empirical-process remainders $R_{1n}^{(b)}$ and $R_{3n}^{(b)}$. For the original sample, Propositions~\SuppOriginalCenteredScoreControlProposition{} and \SuppBoundedOriginalProductScoreProposition{}, together with the rate verification in Supplement~\SuppOriginalInferenceRateVerificationSubsubsection{}, give
\[
R_{1n}^{(0)}=O_p(\delta_{r,n}^2),\qquad
R_{3n}^{(0)}=O_p(\delta_{r,n}\delta_{\omega,n}).
\]
These bounds account for the empirical-process complexity, support selection, and truncation contributions.

For $b\ge1$, the corresponding weighted processes are controlled by separating their original-sample contributions from the multiplier-induced fluctuations. Proposition~\SuppConditionalExponentialProcessControlProposition{} provides uniform bounds for these fluctuations, including the product-marginal weighting effects, and accommodates data-adaptive selection under multiplier weighting. Together with $(\mathrm{NA}_b)$ and the rate verification in Supplement~\SuppOriginalInferenceRateVerificationSubsubsection{}, these bounds yield
\[
R_{1n}^{(b)}=O_{P^*}(\delta_{r,n}^2),\qquad
R_{3n}^{(b)}=O_{P^*}(\delta_{r,n}\delta_{\omega,n}).
\]

The ratio--score interaction term $R_{2n}^{(b)}$ is controlled directly by empirical Cauchy--Schwarz:
\[
\begin{aligned}
|R_{2n}^{(b)}|
&\le \|\widehat r_{k_n}^{(b)}-r^*\|_{n,b}
\|\Delta_{\omega,n}^{(b)}\|_{n,b}=O_{P_b}(\delta_{r,n}\delta_{\omega,n}).
\end{aligned}
\]

It remains to control the clipping remainder $B_{0n}^{(b)}$. Since $\omega_{V,n}^{(b)}=\omega-\Delta_{\omega,n}^{(b)}$, we have
\[
\begin{aligned}
B_{0n}^{(b)}
={}&Q_n^{(b)}\bigl[\{\widehat r_{k_n}^{(b)}-r_{k_n}^{(b)}\}\omega\bigr]-Q_n^{(b)}\bigl[\{\widehat r_{k_n}^{(b)}-r_{k_n}^{(b)}\}\Delta_{\omega,n}^{(b)}\bigr].
\end{aligned}
\]
For the first term, Lemma~\SuppCausalTruncationRemainderLemma{}, together with $t_n\to\infty$, $\|\omega\|_{\infty,2}<\infty$, and the density-ratio rates, gives
\[
Q_n^{(b)}\bigl[\{\widehat r_{k_n}^{(b)}-r_{k_n}^{(b)}\}\omega\bigr]
=O_{P_b}(\delta_{r,n}^2).
\]
For the second term, the nuisance-rate bounds imply $\|\widehat r_{k_n}^{(b)}-r_{k_n}^{(b)}\|_{n,b}=O_{P_b}(\delta_{r,n})$. Empirical Cauchy--Schwarz therefore gives
\[
\begin{aligned}
\left|Q_n^{(b)}\bigl[\{\widehat r_{k_n}^{(b)}-r_{k_n}^{(b)}\}\Delta_{\omega,n}^{(b)}\bigr]\right|
\le\|\widehat r_{k_n}^{(b)}-r_{k_n}^{(b)}\|_{n,b}
\|\Delta_{\omega,n}^{(b)}\|_{n,b}
=O_{P_b}(\delta_{r,n}\delta_{\omega,n}).
\end{aligned}
\]
Consequently, $B_{0n}^{(b)}=O_{P_b}(\delta_{r,n}^2+\delta_{r,n}\delta_{\omega,n})$.

For $b=0$, the four established bounds yield
\[
R_{1n}^{(0)}+B_{0n}^{(0)}+R_{2n}^{(0)}+R_{3n}^{(0)}
=O_p(\delta_{r,n}^2+\delta_{r,n}\delta_{\omega,n})=o_p(n^{-1/2})
\]
by Assumption~\ref{assump:causal_first_order_rates}. For $b\ge1$, the verified conditional process bounds and $(\mathrm{NA}_b)$ give the same $o_{P^*}(n^{-1/2})$ nuisance remainder. Thus, for each index $b\ge0$ under the corresponding assumptions,
\begin{equation}
\widehat\Psi_n^{(b)}(\bt^*) = \mathbb P_n^{(b)} \{r^*(\psi^*-\omega)\} + P_{n,\otimes}^{(b)}\omega + o_{P_b}(n^{-1/2}).
\label{eq:main_inference_pre_hajek}
\end{equation}

\emph{H\'ajek projection of the product-marginal term.}
Define $a_T(t) := \int\omega(t,\x)\,dP_X(\x)$ and $a_X(\x) := \int\omega(t,\x)\,dP_T(t)$. By the density-ratio identity $r^*=d(P_T\otimes P_X)/dQ$ and the population first-order condition, $(P_T\otimes P_X)\omega=Q(r^*\omega)=\Psi(\bt^*)=0$. Hence $P_Ta_T=P_Xa_X=0$. Furthermore, $a_T(T) = \E\{ r^*(T,\X)\omega(T,\X)\mid T \}$ and $a_X(\X) = \E\{ r^*(T,\X)\omega(T,\X)\mid\X \}$.

Expanding the product measure around $P_T\otimes P_X$ gives the exact decomposition
\begin{equation}
P_{n,\otimes}^{(b)}\omega = Q_n^{(b)} \{a_T(T)+a_X(\X)\} + D_n^{(b)},
\label{eq:main_inference_hajek}
\end{equation}
where $D_n^{(b)} := [ \bigl(P_{n,T}^{(b)}-P_T\bigr) \otimes \bigl(P_{n,X}^{(b)}-P_X\bigr) ]\omega$. The centered second-order product-marginal bound in Proposition~\SuppProductMultiplierStabilityProposition{} yields $D_n^{(b)} = o_{P_b}(n^{-1/2})$. This bound includes the same-sample diagonal contribution and, for $b\geq1$, the multiplier-weighted second-order remainder.

Substituting \eqref{eq:main_inference_hajek} into \eqref{eq:main_inference_pre_hajek}, and noting that $a_T(T)+a_X(\X)$ is a function of $\Z$ only, gives
\begin{equation}
\widehat\Psi_n^{(b)}(\bt^*) = \mathbb P_n^{(b)} \xi(O;\bt^*) + o_{P_b}(n^{-1/2}),
\label{eq:main_inference_score_linearization}
\end{equation}
where $\xi$ is defined in \eqref{eq:normality_influence_function}.

\emph{From the score expansion to the estimator.}
Since $\xi(O;\bt^*)$ is centered with finite second moment, \eqref{eq:main_inference_score_linearization} gives $\widehat\Psi_n^{(b)}(\bt^*)=O_{P_b}(n^{-1/2})$ for both the original sample and normalized exponential-multiplier weights. Together with the consistency established in Proposition~\SuppCausalUniformArgminProposition{}, this permits the local M-estimation expansion in Lemma~\SuppLocalWeightedMEstimationLemma{}. Combining that expansion with \eqref{eq:main_inference_score_linearization} gives the unified Bahadur representation
\begin{equation}
\widehat\bt^{(b)}-\bt^* = -U^{-1} \mathbb P_n^{(b)} \xi(O;\bt^*) + o_{P_b}(n^{-1/2}).
\label{eq:main_unified_weighted_bahadur}
\end{equation}

For $b=0$, \eqref{eq:main_unified_weighted_bahadur} becomes $\widehat\bt-\bt^* = -U^{-1} \frac1n\sum_{i=1}^n \xi(O_i;\bt^*) + o_p(n^{-1/2})$. By the population score condition, $\E\{\xi(O;\bt^*)\}=0$. Moreover, the boundedness of $r^*$ and $\omega$, together with Assumption~\ref{assump:causal_local_regularity}(iv), implies $\Sigma := \E [ \xi(O;\bt^*)\xi(O;\bt^*)^\top ] <\infty$. The multivariate central limit theorem therefore gives $\sqrt n (\widehat\bt-\bt^*) \overset d\longrightarrow N( 0, U^{-1}\Sigma U^{-\top} )$, which proves Theorem~\ref{thm:normality}.

For $b\geq1$, subtracting the $b=0$ representation from \eqref{eq:main_unified_weighted_bahadur} gives, conditionally on the observed sample and in probability under the original sampling law,
\begin{equation}
\sqrt n (\widehat\bt^{(b)}-\widehat\bt) = -U^{-1} \frac1{\sqrt n} \sum_{i=1}^n \{w_i^{(b)}-1\} \xi(O_i;\bt^*) + o_{P^*}(1).
\label{eq:main_bootstrap_bahadur}
\end{equation}

Let $\bar\xi_n := \frac1n\sum_{i=1}^n \xi(O_i;\bt^*)$. Since $w_i^{(b)}=e_i^{(b)}/\bar e^{(b)}$, we have the exact identity
\[
\frac1{\sqrt n} \sum_{i=1}^n \{w_i^{(b)}-1\} \xi(O_i;\bt^*) = \frac1{\bar e^{(b)}} \frac1{\sqrt n} \sum_{i=1}^n \{e_i^{(b)}-1\} \{\xi(O_i;\bt^*)-\bar\xi_n\}.
\]
Furthermore, $\bar e^{(b)} = 1+O_{P^*}(n^{-1/2})$ in probability under the original sampling law, and $\frac1n \sum_{i=1}^n \{\xi(O_i;\bt^*)-\bar\xi_n\} \{\xi(O_i;\bt^*)-\bar\xi_n\}^\top \overset p\longrightarrow \Sigma$. The conditional multiplier central limit theorem therefore implies $\frac1{\sqrt n} \sum_{i=1}^n \{w_i^{(b)}-1\} \xi(O_i;\bt^*) \rightsquigarrow_P N(0,\Sigma)$. Combining this with \eqref{eq:main_bootstrap_bahadur} yields $\sqrt n (\widehat\bt^{(b)}-\widehat\bt) \rightsquigarrow_P N( 0, U^{-1}\Sigma U^{-\top} )$, which proves Theorem~\ref{thm:bootstrap}.
\end{proof}
\section{Numerical Studies}
\label{sec:simulation}

We conduct simulation studies to evaluate the finite-sample performance of APPDRE in causal inference settings under both continuous and binary treatments. We consider a range of causal estimands, including average treatment effects (ATEs), quantile treatment effects (QTEs), average dose-response functions (ADRFs), and quantile dose-response functions (QDRFs). We compare APPDRE with several benchmark methods in terms of estimation accuracy and, where applicable, confidence interval performance. Detailed data-generating mechanisms, tuning procedures, and implementation details are provided in Supplement~\SuppExperimentSection{}.

\subsection{Simulation Design}
\label{subsec:simulation_design}

\paragraph*{Continuous treatment}
We generate $\X_i\sim N(0,I_p)$ and construct treatment according to $T_i = \mu_T(\X_i)+\varepsilon_{T,i}$, where $\mu_T(\X_i) = (K^*)^{-1/2} \sum_{k=1}^{K^*} h_k(\X_i^\top\boldsymbol\beta_k)$, with sparse projection directions $\boldsymbol\beta_k$ and nonlinear ridge functions $h_k$.
Outcomes are generated as $Y_i = m_0(\X_i) + \theta(T_i) + \varepsilon_{Y,i}$, where $m_0$ is a nonlinear multi-index function, $\theta(\cdot)$ is a nonlinear dose-response curve, and $\varepsilon_{Y,i}$ is heteroscedastic in $T_i$.
We set $K^*=5$, with three projection directions shared by $\mu_T$ and $m_0$ and two additional directions entering only $\mu_T$.
We evaluate ADRFs and QDRFs at $\tau\in\{0.25,0.50,0.75\}$ for $p\in\{25,50\}$ and $N\in\{1000,2000\}$.

\paragraph*{Binary treatment}
We generate $\X_i\sim N(0,I_p)$. Conditional on the covariates, treatment is assigned according to $T_i\mid\X_i\sim\operatorname{Bernoulli}\{e(\X_i)\}$. The propensity score $e(\X)$ is obtained by truncating $e_0(\X)=\operatorname{expit}\bigl\{2(K^*)^{-1/2}\sum_{k=1}^{K^*}f_k(\X^\top\boldsymbol\beta_k)\bigr\}$ away from zero and one.
Potential outcomes are generated as $Y_i(0)=m_0(\X_i)+\varepsilon_i$ and $Y_i(1)=m_0(\X_i)+\tau(\X_i)+\varepsilon_i$, where $\tau(\X)$ denotes the heterogeneous treatment effect function.
We consider $p=50$, $K^*\in\{3,5\}$, and $N\in\{1000,2000\}$, and evaluate ATE and QTE estimation.

\paragraph*{Competitors and evaluation metrics}
To assess the effect of outcome augmentation, we include RPPDRE, the ratio-only special case of APPDRE.
For continuous treatments, additional benchmarks include Kennedy's doubly robust estimator \cite{kennedyNonparametricMethodsDoubly2017}, discriminative density ratio estimation (Disc-DRE), uLSIF \cite{kanamoriLeastsquaresApproachDirect2009}, and VCNet \cite{nieVCNetFunctionalTargeted2020}.
For binary treatments, we additionally consider Dragonnet \cite{shi2019dragonnet}, uLSIF, RieszNet \cite{Victor2022riesznet}, localized double machine learning (LDML) \cite{kallus2024ldml}, and an unadjusted estimator as a reference for confounding bias.
We report bias, empirical standard error (SE), and root mean squared error (RMSE). For ATEs and QTEs, we also report empirical coverage probabilities (CP) and average widths (AW) of nominal $95\%$ confidence intervals.
Additional simulation results are provided in Supplement~\SuppExperimentSection{}.

\subsection{Continuous Treatment}

We first examine ADRF and QDRF estimation under nonlinear multi-index confounding.

\begin{figure}[htbp]
    \centering
    \includegraphics[width=0.9\textwidth]{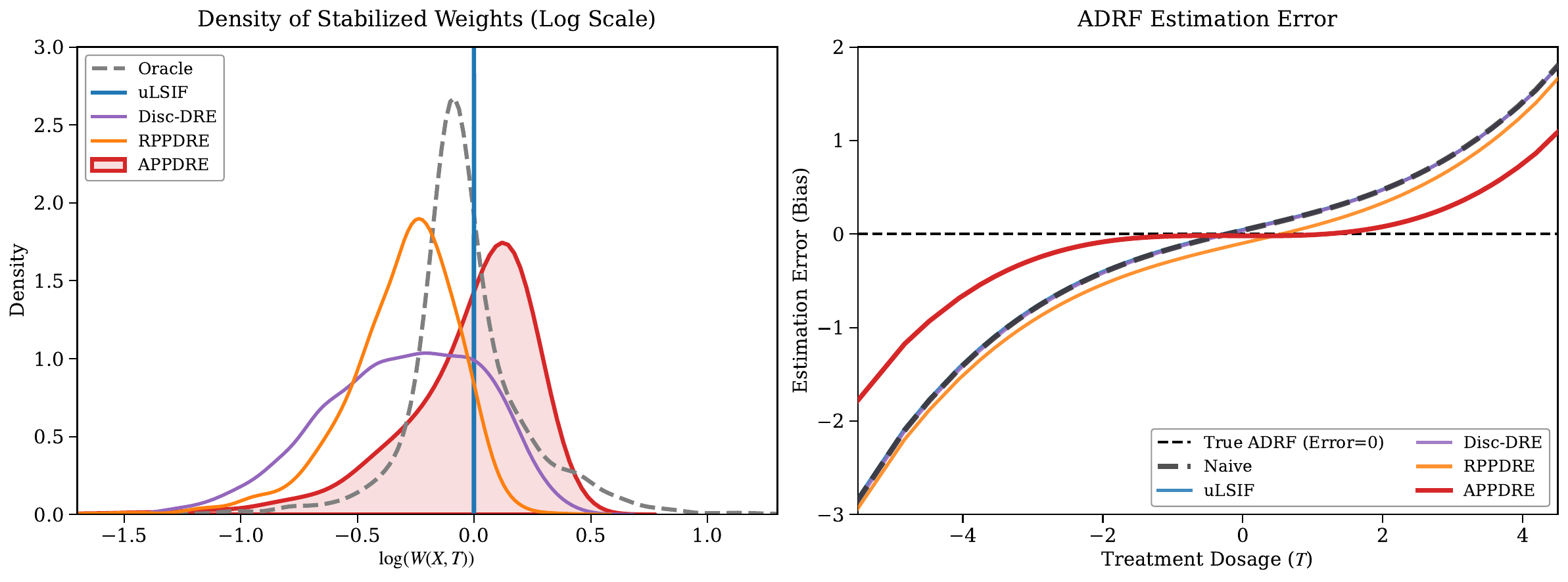}
    \vspace{-0.5cm}
    \caption{
    Stabilized weights and ADRF estimation errors in the continuous-treatment
    setting with $N=2000$ and $p=50$.
    The left panel compares the distributions of estimated log stabilized weights with the oracle weights, and the right panel reports pointwise ADRF estimation errors over the treatment range; zero denotes exact recovery.
    }
    \label{fig:continuous_weight_adrf}
\end{figure}

Figure~\ref{fig:continuous_weight_adrf} presents the estimated stabilized weights and ADRF estimation errors for $N=2000$ and $p=50$. APPDRE achieves smaller ADRF errors over much of the treatment range, particularly away from the center of the treatment distribution.

Table~\ref{tab:adrf_qdrf_results} summarizes estimation performance across $p\in\{25,50\}$ and $N\in\{1000,2000\}$, based on 100 Monte Carlo replications.

\begin{table}[htbp]
\centering
\caption{ADRF and QDRF estimation performance across sample sizes and covariate dimensions.}
\label{tab:adrf_qdrf_results}
\resizebox{\textwidth}{!}{
\begin{threeparttable}
\begin{tabular}{cl ccc ccc ccc ccc}
\toprule
& & \multicolumn{6}{c}{$p=25$} & \multicolumn{6}{c}{$p=50$} \\
\cmidrule(lr){3-8} \cmidrule(lr){9-14}
& & \multicolumn{3}{c}{$N=1000$} & \multicolumn{3}{c}{$N=2000$} & \multicolumn{3}{c}{$N=1000$} & \multicolumn{3}{c}{$N=2000$} \\
\cmidrule(lr){3-5} \cmidrule(lr){6-8} \cmidrule(lr){9-11} \cmidrule(lr){12-14}
Estimand & Method & Bias & SE & RMSE & Bias & SE & RMSE & Bias & SE & RMSE & Bias & SE & RMSE \\
\midrule

\multirow{6}{*}{ADRF} 
& APPDRE & \textbf{0.3708} & 0.3061 & \textbf{0.5065} & \textbf{0.1105} & 0.2290 & \textbf{0.2707} & \textbf{0.2612} & 0.5591 & 0.6573 & \textbf{0.1704} & 0.1932 & \textbf{0.2791} \\
& RPPDRE & 0.4998 & 0.3378 & 0.6298 & 0.4142 & 0.3166 & 0.5498 & 0.4570 & 0.2982 & 0.5655 & 0.4908 & 0.2476 & 0.5748 \\
& Kennedy-DR & \underline{0.3838} & 0.4741 & 0.6472 & \underline{0.2758} & 0.3325 & \underline{0.4559} & \underline{0.4008} & 0.4982 & 0.6778 & \underline{0.3151} & 0.3629 & \underline{0.5073} \\
& Disc-DRE & 0.4921 & \underline{0.2553} & 0.5704 & 0.4641 & \underline{0.1734} & 0.5076 & 0.4788 & \underline{0.2548} & \underline{0.5631} & 0.4846 & \underline{0.1832} & 0.5314 \\
& uLSIF & 0.4897 & \textbf{0.2481} & \underline{0.5645} & 0.4652 & \textbf{0.1671} & 0.5067 & 0.4760 & \textbf{0.2433} & \textbf{0.5551} & 0.4833 & \textbf{0.1760} & 0.5285 \\
& VCNet & 1.6112 & 1.1578 & 2.0898 & 0.6659 & 0.7986 & 1.1413 & 2.5534 & 0.9722 & 2.8014 & 1.8631 & 0.9613 & 2.1643 \\
\midrule

\multirow{4}{*}{$\tau=0.25$} 
& APPDRE & \textbf{0.3723} & 0.3696 & \textbf{0.5484} & \textbf{0.2318} & 0.2454 & \textbf{0.3487} & \textbf{0.2874} & 0.4032 & \textbf{0.5138} & \textbf{0.2236} & 0.2716 & \textbf{0.3713} \\
& RPPDRE & 0.5138 & 0.3961 & 0.6763 & \underline{0.4644} & 0.3904 & 0.6342 & \underline{0.4873} & 0.4933 & 0.7232 & \underline{0.4900} & 0.3170 & 0.6162 \\
& Disc-DRE & \underline{0.4981} & \underline{0.3444} & 0.6248 & 0.4793 & \underline{0.2390} & 0.5515 & 0.4922 & \underline{0.3612} & 0.6354 & 0.4978 & \underline{0.2494} & 0.5772 \\
& uLSIF & 0.5048 & \textbf{0.3263} & \underline{0.6203} & 0.4821 & \textbf{0.2317} & \underline{0.5509} & 0.4973 & \textbf{0.3387} & \underline{0.6246} & 0.4948 & \textbf{0.2367} & \underline{0.5685} \\
\midrule

\multirow{4}{*}{$\tau=0.50$} 
& APPDRE & \textbf{0.3317} & 0.3555 & \textbf{0.5096} & \textbf{0.1813} & 0.2368 & \textbf{0.3205} & \textbf{0.2272} & 0.3830 & \textbf{0.4710} & \textbf{0.2355} & 0.2438 & \textbf{0.3531} \\
& RPPDRE & 0.4729 & 0.3775 & 0.6342 & \underline{0.4361} & 0.3942 & 0.6206 & 0.4875 & 0.5173 & 0.7466 & 0.4977 & 0.2957 & 0.6060 \\
& Disc-DRE & 0.4795 & \underline{0.3201} & 0.5960 & 0.4773 & \underline{0.2141} & 0.5386 & 0.4784 & \underline{0.3333} & 0.6089 & 0.4852 & \underline{0.2361} & 0.5544 \\
& uLSIF & \underline{0.4678} & \textbf{0.3075} & \underline{0.5766} & 0.4767 & \textbf{0.2100} & \underline{0.5367} & \underline{0.4770} & \textbf{0.3212} & \underline{0.6002} & \underline{0.4850} & \textbf{0.2273} & \underline{0.5506} \\
\midrule

\multirow{4}{*}{$\tau=0.75$} 
& APPDRE & \textbf{0.3419} & 0.3697 & \textbf{0.5276} & \textbf{0.1897} & 0.2434 & \textbf{0.3274} & \textbf{0.2540} & 0.3829 & \textbf{0.4816} & \textbf{0.2427} & 0.2511 & \textbf{0.3617} \\
& RPPDRE & 0.4848 & 0.3899 & 0.6506 & \underline{0.4403} & 0.3549 & 0.5959 & 0.4857 & 0.4869 & 0.7237 & 0.4900 & 0.2952 & 0.6000 \\
& Disc-DRE & 0.4859 & \underline{0.3292} & 0.6082 & 0.4729 & \underline{0.2369} & 0.5459 & 0.4818 & \underline{0.3295} & 0.6072 & 0.4874 & \underline{0.2431} & 0.5629 \\
& uLSIF & \underline{0.4801} & \textbf{0.3132} & \underline{0.5933} & 0.4701 & \textbf{0.2249} & \underline{0.5385} & \underline{0.4780} & \textbf{0.3170} & \underline{0.5982} & \underline{0.4807} & \textbf{0.2300} & \underline{0.5507} \\

\bottomrule
\end{tabular}

\begin{tablenotes}
\footnotesize
\item
Boldface and underlining indicate the lowest and second-lowest values, respectively, within each setting.
\end{tablenotes}

\end{threeparttable}
}
\end{table}

APPDRE achieves the smallest absolute ADRF bias in all four settings and the lowest ADRF RMSE in three of them. For QDRF estimation, APPDRE attains the smallest absolute bias and RMSE across all quantile levels and simulation settings.
Compared with other benchmark methods, APPDRE generally achieves greater bias reduction, while methods such as uLSIF and Disc-DRE tend to exhibit lower estimation variability. The RMSE of APPDRE also decreases with increasing sample size across all reported settings.
Relative to its ratio-only counterpart RPPDRE, APPDRE reduces absolute bias across all reported settings and improves RMSE in most cases.
Overall, these results highlight the benefits of outcome-guided basis selection for accurate estimation of both mean- and quantile-based causal targets.

\subsection{Binary Treatment and Inference}

Table~\ref{tab:binary_merged_results} reports ATE and QTE results for the setting with $K^*=3$, $p=50$, and $N\in\{1000,2000\}$. Supplement~\SuppExperimentSection{} reports results for $K^*=5$, which adds two projection directions to each of the treatment and outcome models.

\begin{table}[htbp]
\centering
\caption{ATE and QTE estimation and inference results with $K^*=3$ and $p=50$.}
\label{tab:binary_merged_results}
\scriptsize
\setlength{\tabcolsep}{4.5pt}
\begin{threeparttable}
\begin{tabular}{clccccc|ccccc}
\toprule
& & \multicolumn{5}{c|}{$N=1000$} & \multicolumn{5}{c}{$N=2000$} \\
\cmidrule(lr){3-7} \cmidrule(lr){8-12}
Target & Method & Bias & SE & RMSE & CP & AW & Bias & SE & RMSE & CP & AW \\
\midrule

\multirow{5}{*}{ATE}
& APPDRE & \underline{0.0388} & \textbf{0.3231} & \textbf{0.3238} & 0.93 & 1.2432 & 0.0391 & \underline{0.2424} & \textbf{0.2443} & 0.93 & 0.8906 \\
& RPPDRE & 0.0737 & 0.3613 & 0.3669 & 0.90 & 1.2845 & 0.1231 & 0.2464 & 0.2743 & 0.90 & 0.8751 \\
& Dragonnet & -0.0405 & 0.3804 & 0.3806 & 0.91 & 1.2987 & \textbf{-0.0033} & 0.2816 & 0.2802 & 0.90 & 0.8900 \\
& uLSIF & 0.0691 & \underline{0.3474} & \underline{0.3525} & 0.88 & 1.1960 & 0.1189 & \textbf{0.2370} & 0.2641 & 0.88 & 0.8361 \\
& RieszNet & \textbf{-0.0017} & 0.4005 & 0.3985 & 0.36 & 0.2935 & \underline{0.0105} & 0.2612 & \underline{0.2601} & 0.81 & 0.7109 \\

\midrule

\multirow{4}{*}{QTE ($\tau=0.25$)}
& APPDRE & -0.0362 & \textbf{0.4837} & \textbf{0.4826} & 0.91 & 1.7834 & \textbf{0.0025} & \textbf{0.3094} & \textbf{0.3078} & 0.94 & 1.2015 \\
& RPPDRE & \textbf{-0.0280} & \underline{0.4934} & \underline{0.4917} & 0.91 & 1.7618 & -0.0245 & 0.4223 & 0.4209 & 0.95 & 1.2573 \\
& uLSIF & \underline{-0.0313} & 0.4961 & 0.4946 & 0.94 & 1.6774 & \underline{0.0100} & \underline{0.3197} & \underline{0.3182} & 0.92 & 1.1657 \\
& LDML & -0.1776 & 0.6160 & 0.6381 & 0.88 & 2.1133 & -0.0892 & 0.3837 & 0.3921 & 0.93 & 1.3985 \\

\cmidrule(lr){1-12}

\multirow{4}{*}{QTE ($\tau=0.50$)}
& APPDRE & -0.0499 & \underline{0.4436} & \underline{0.4442} & 0.94 & 1.6325 & \textbf{0.0218} & \underline{0.2832} & \underline{0.2826} & 0.95 & 1.0978 \\
& RPPDRE & \textbf{-0.0092} & 0.4576 & 0.4554 & 0.92 & 1.6127 & \underline{0.0220} & 0.3101 & 0.3094 & 0.96 & 1.1571 \\
& uLSIF & \underline{-0.0193} & \textbf{0.4246} & \textbf{0.4229} & 0.95 & 1.5496 & 0.0485 & \textbf{0.2754} & \textbf{0.2783} & 0.94 & 1.0556 \\
& LDML & -0.1702 & 0.5080 & 0.5333 & 0.94 & 2.0276 & -0.0359 & 0.3548 & 0.3548 & 0.93 & 1.2953 \\

\cmidrule(lr){1-12}

\multirow{4}{*}{QTE ($\tau=0.75$)}
& APPDRE & \textbf{0.0712} & \underline{0.4809} & \underline{0.4838} & 0.92 & 1.7117 & \underline{0.1513} & \underline{0.3100} & \textbf{0.3436} & 0.92 & 1.2016 \\
& RPPDRE & 0.1066 & 0.4976 & 0.5065 & 0.91 & 1.7326 & 0.1782 & 0.3167 & 0.3620 & 0.90 & 1.2452 \\
& uLSIF & \underline{0.0809} & \textbf{0.4785} & \textbf{0.4829} & 0.92 & 1.6515 & 0.1810 & \textbf{0.3068} & \underline{0.3549} & 0.90 & 1.1670 \\
& LDML & -0.0895 & 0.5244 & 0.5294 & 0.97 & 2.1353 & \textbf{0.0795} & 0.3520 & 0.3591 & 0.97 & 1.4009 \\

\bottomrule
\end{tabular}

\begin{tablenotes}
\footnotesize
\item
Boldface and underlining indicate the best and second-best values for absolute bias, SE, and RMSE within each target and sample size; CP and AW are not ranked.
\end{tablenotes}

\end{threeparttable}
\end{table}

Across both ATE and QTE targets, APPDRE generally achieves smaller absolute bias and consistently lower RMSE than its ratio-only counterpart RPPDRE.
Compared with the other benchmark methods, APPDRE achieves the lowest or near-lowest RMSE across the simulation settings, while maintaining empirical coverage close to the nominal level in most cases.
Overall, these results complement the asymptotic conclusions of Theorems~\ref{thm:normality}--\ref{thm:bootstrap} and illustrate the finite-sample benefits of outcome-guided representation learning and the proposed inference procedure.

\section{Discussion}
\label{sec:discussion}

This paper develops APPDRE, an outcome-augmented additive projection-pursuit framework for high-dimensional causal inference. By jointly exploiting density-ratio and outcome information, APPDRE learns representations relevant to downstream causal estimation while achieving exact empirical balancing through global density-ratio refitting. We establish non-asymptotic convergence guarantees for density ratio estimation with favorable dependence on dimensionality, and connect outcome learning to the approximation of bias-relevant scores. Together, score approximation and empirical balancing enable second-order control of nuisance-induced bias under suitable conditions, yielding semiparametrically efficient estimation and valid multiplier-bootstrap inference for both mean- and quantile-based causal targets.

Beyond causal inference, the proposed additive projection-pursuit framework offers a flexible approach to other distributional reweighting problems, including covariate shift and transfer learning. Its high-dimensional convergence properties are particularly relevant when distributional differences exhibit low-dimensional structure. More broadly, the idea of incorporating task-specific information into density-ratio learning may provide a useful direction for tailoring density ratio estimation to a wider range of downstream statistical objectives.

\endgroup

\section*{AI Statement}

Generative AI tools were used to assist with the exploration of proof strategies, intermediate mathematical derivations, language refinement, and the development and debugging of computational code. The authors have  reviewed all AI-generated content and assume full responsibility for the  manuscript.

\bibliographystyle{plainnat}
\bibliography{refs}

\end{document}